\pdfoutput=1
\documentclass[preprint,12pt]{elsarticle}

\usepackage[T1]{fontenc}
\usepackage[utf8]{inputenc}
\usepackage{amsmath,amssymb}
\usepackage{newtxtext,newtxmath}
\usepackage{booktabs}
\usepackage{multirow}
\usepackage{array}
\usepackage{tabularx}
\usepackage{graphicx}
\usepackage[dvipsnames]{xcolor}
\usepackage[margin=1.8cm]{geometry}
\usepackage{microtype}
\usepackage[switch]{lineno}
\usepackage[hidelinks]{hyperref}
\usepackage{enumitem}
\usepackage{caption}
\usepackage{subcaption}
\usepackage{pgfplots}
\pgfplotsset{compat=1.18}
\usepgfplotslibrary{groupplots}
\usetikzlibrary{arrows.meta,positioning,fit,backgrounds,calc,patterns}

\setlist[itemize]{leftmargin=1.4em,itemsep=1pt,topsep=2pt}
\setlist[enumerate]{leftmargin=1.6em,itemsep=1pt,topsep=2pt}

\biboptions{numbers,sort&compress}

\newcommand{\code}[1]{\texttt{\small #1}}

\makeatletter\def\ps@pprintTitle{\let\@oddhead\@empty\let\@evenhead\@empty\def\@oddfoot{\reset@font\hfil\thepage\hfil}\let\@evenfoot\@oddfoot}\makeatother
\IfFileExists{\jobname.aux}{}{
\emailauthor{jorge.g@ua.es}{Jorge Garc\'ia-Carrasco\texorpdfstring {\corref {cor1}}{}}
\emailauthor{amate@dlsi.ua.es}{Alejandro Mat\'e}
\emailauthor{jtrujillo@dlsi.ua.es}{Juan Trujillo}
\Newlabel{cor1}{1}
\Newlabel{ua}{a}
}
\begin{document}

\begin{frontmatter}

\title{Extracting Task-Specific Submodels from Large Language Models at the Neuron Level}

\author[ua]{Jorge Garc\'ia-Carrasco\texorpdfstring{\corref{cor1}}{}}
\ead{jorge.g@ua.es}
\author[ua]{Alejandro Mat\'e}
\ead{amate@dlsi.ua.es}
\author[ua]{Juan Trujillo}
\ead{jtrujillo@dlsi.ua.es}
\cortext[cor1]{Corresponding author.}
\affiliation[ua]{organization={Department of Software and Computing Systems, University of Alicante},
            addressline={Carretera de San Vicente del Raspeig, s/n},
            city={Alicante},
            postcode={03690},
            country={Spain}}

\begin{abstract}
Large language models (LLMs) handle many tasks, but serving a full model in a single-task pipeline
wastes compute. Existing circuit-extraction methods build standalone submodels by removing entire
attention heads or multilayer perceptron (MLP) blocks, a granularity too coarse for practical
deployment budgets. We move extraction to individual MLP neurons, scoring channels with a
task-margin objective and a Fisher-diagonal saliency, ranking them globally to set each layer's
width, and removing them over 32 iterative steps. We evaluate indirect object identification,
multiple-choice arithmetic addition, color copying, and science question answering across
Llama-3.1-8B, Qwen3-4B, and Mistral-7B-v0.3, alongside a 27B-parameter scaling test on Qwen3.8-27B.
On Llama-3.1-8B, deleting 16 of 32 MLP blocks saves 34.85\% of floating-point operations (FLOPs)
but drops accuracy to between 0.048 and 0.523; at the same 34.85\% FLOPs reduction, our neuron
submodel maintains 0.836 to 1.000, and the smallest submodel retaining 95\% of parent accuracy
saves 27.9\% to 55.8\% of FLOPs. Task specificity, measured as accuracy under own-task versus
wrong-task calibration, is strong for arithmetic addition but unstable for color copying. Under
white-box adversarial suffixes, attack success rates relative to the parent change by $-11.6$,
$+2.4$, and $+3.2$ percentage points on Llama-3.1-8B and $+1.4$ to $+3.7$ on Mistral-7B-v0.3,
whereas Qwen3-4B drops by $41.9$ to $53.8$ points ($p<0.001$), an ordering clean decision margins
do not explain. These findings establish neuron-level extraction as a practical way to build
standalone single-task LLMs, while showing that clean accuracy alone guarantees neither behavioral
isolation nor predictable adversarial robustness.
\end{abstract}


\end{frontmatter}

\section{Introduction}
\label{sec:intro}

Large Language Models (LLMs) are trained on broad data in a self-supervised manner and
have shown impressive performance across a wide range of tasks, such as answering
questions, performing arithmetic operations, following formats and resolving entities
\citep{brown2020, touvron2023, grattafiori2024llama, qwen2025}. This breadth is what
makes them valuable, but it is also what makes serving them expensive: every behavior
that the model learned is carried by every copy that is deployed, in memory, in latency
and in energy, whether the application exercises it or not. In many practical pipelines,
the application exercises exactly one behavior. For that step, serving the whole model
is wasteful. Mechanistic interpretability (MI) suggests that it is also unnecessary,
since a behavior tends to be carried by a small subset of the components of the model,
which is known as a \emph{circuit} \citep{olah2020, elhage2021}.

Most of the MI literature, however, focuses on identifying and explaining such circuits
and does not extract them into submodels for independent deployment and execution. In
previous work, we showed that a circuit can be turned into a submodel
rather than a mask \citep{garciacarrasco2025aaai}. The components outside the circuit are deleted from
the weights, the surviving matrices are materialized as a dense checkpoint, and the
checkpoint is loaded without its parent, so that the cost of inference is set by the
submodel instead of by the original model. We evaluated the approach on GPT-2 Small, on
three tasks whose circuits had been identified manually in previous works (acronym prediction
\citep{garciacarrasco2024acronym}, IOI \citep{wang2023ioi} and greater-than
\citep{hanna2023greater}), and the resulting submodels were up to 82.77\% smaller in the number of
parameters while still performing the task. The same circuit machinery has also been used to
detect vulnerabilities in a model rather than to compress it \citep{garciacarrasco2024ijcai}.
These results show that the operation is possible: a
circuit can become a standalone model. However, they were obtained on a small and relatively
old model and on tasks whose circuits were already known, and they do not tell us how much
of a modern model can be removed in this way on harder tasks.

The previous method removes whole attention heads and, optionally, whole MLP blocks. A circuit,
however, is usually a set of neurons distributed across layers, so deleting a whole MLP block removes
many channels that the task uses and keeps no partial version of the block. At a matched realized
budget of 34.85\% of the FLOPs, deleting 16 of the 32 MLP blocks of Llama-3.1-8B leaves the four tasks
of this paper between 0.048 and 0.523 accuracy, whereas removing 50\% of the MLP neurons at the same
budget keeps between 0.836 and 1.000 (Section~\ref{sec:block}). Our reading is that the unit, rather
than the score, is the cause, which is why we move to the individual MLP channel, a unit that can
remove part of a block and leave the rest.

Moving to that unit is not possible with the previous selection procedure. Exact greedy ablation needs
one forward pass per candidate component, which is affordable on GPT-2 Small but not on Llama-3.1-8B,
where the MLP alone has 458{,}752 channels, and the procedure is repeated at each step of the schedule.
Our selector follows the GISP recipe: a global ranking over an iterative schedule, with a task-margin
loss for multi-option tasks \citep{wang2026gisp}. We keep that recipe and change the score. GISP ranks a
structure by the first-order term of the loss expansion; we replace that term with a
Fisher/OBD-diagonal saliency of the same task margin.

In this work, we modernize the selection so that the extraction can be performed at the
neuron level without ablating neurons one by one. We (i) score every channel
with a Fisher/OBD-diagonal saliency of a task-margin loss, so that one sweep over 32
calibration examples, each with its own backward, yields the score of all the channels at
once; (ii) define the loss as a margin between the
correct candidate and the distractors, so that the score is aligned with the task instead
of with the likelihood of the correct answer alone; (iii) rank the channels globally
across layers, so that the selector also decides how much width each layer keeps; (iv)
apply the removal iteratively, in 32 steps, so that every decision is made on the model
that has already been cut; and (v) state the budget as a fraction of channels and report the realized FLOPs of the
resulting submodel. With these changes, the
selection costs 992 per-example backward passes instead of a per-candidate sweep, and the
resulting submodel is a dense model that is materialized and loaded without its parent;
Figure~\ref{fig:pipeline} gives an overview of the resulting pipeline. We
evaluate the coverage of the method on four tasks and three model families (Llama-3.1-8B,
Qwen3-4B and Mistral-7B-v0.3), with a 27B-parameter scaling test on Qwen3.8-27B. We study task
specificity at two budgets on Llama-3.1-8B and at 50\% on the additional model families, and
adversarial robustness on all three families.

The results show that the neuron submodel keeps most of the parent's accuracy at the budget. We also
evaluate whether the submodel is specific to the task that calibrated it and whether it inherits the
parent's adversarial vulnerability. The specificity matrix shows a distinct arithmetic calibration, a
clear ARC-Easy calibration on Qwen and at the 70\% Llama budget, and a copy-colors column that changes
with the calibration sample. The attack shows a null on Llama, a small easier-to-break effect on
Mistral, and a large harder-to-break effect on Qwen, and clean decision margins do not predict the sign
of these effects across the three families. Section~\ref{sec:setup} defines the tasks and slices, and
Sections~\ref{sec:specificity} and~\ref{sec:robustness} report the per-cell results and the attack
controls.

All comparisons are controlled: every configuration runs against the previous component unit and
against the activation-weighted uniform baseline at the same realized budget. We do not claim a
compression state of the art, and Section~\ref{sec:limitations} lists the external baselines we do not
run.

The contributions of this work are:
\begin{itemize}
\item We show that the component unit of previous submodel extraction removes too much at the budgets a
      modern model needs. At a matched realized budget, a forced block cut loses the tasks, whereas a
      neuron cut retains most of the parent's accuracy.
\item We modernize the extraction to the MLP neuron with (i) a task-margin objective, tested against
      cross-entropy, (ii) a Fisher/OBD-diagonal saliency, (iii) a global ranking that sets each layer's
      width, (iv) a 32-step iterative schedule and (v) an explicit realized-FLOP budget. The selector
      follows the GISP recipe with a different score.
\item We measure the deployment frontier, i.e. the smallest submodel that keeps 95\% of its parent's
      accuracy on each task, and we report the coverage curves and the per-layer profile of the
      removals.
\item We evaluate the submodels on task specificity and adversarial robustness, and we report where the
      gain does not reach: specificity is clear on arithmetic addition and unstable on copy-colors, and
      robustness ranges from a null on Llama to a large gain on Qwen, a pattern that clean decision
      margins do not predict.
\end{itemize}

The rest of the paper is structured as follows. Section~\ref{sec:related} reviews the
related work. Section~\ref{sec:method} describes the neuron-level extraction.
Section~\ref{sec:setup} presents the models, tasks and protocol. Section~\ref{sec:coverage}
reports the coverage and the frontier, Section~\ref{sec:specificity} the task-specificity
matrix and Section~\ref{sec:robustness} the attack. Section~\ref{sec:discussion} discusses
the results and the limitations, and Section~\ref{sec:conclusion} concludes the paper.

\section{Related work}
\label{sec:related}
\subsection{Task-specific submodel extraction}
Garc{\'\i}a-Carrasco et al.~\citep{garciacarrasco2025aaai} turn a circuit into a deployment artifact rather than an explanation. The unit is an attention head or, optionally, a whole MLP block, and the selector is an exact greedy ablation that removes components while a KL-divergence threshold on the task's next-token distribution is not exceeded, so every candidate costs a forward pass. On GPT-2 Small, with 156 candidates, and on three tasks whose circuits had been identified by hand (acronym prediction, IOI and greater-than), the selected components are deleted from the weights, the survivors are materialized as a standalone checkpoint, and the checkpoint is reloaded without its parent, reporting up to 82.77\% parameter reduction. The same circuit machinery was later used to detect vulnerabilities rather than to shrink a model \citep{garciacarrasco2024ijcai}. Both lines of work show that the artifact can be built, but neither provides a unit and a selector that a modern model and a modern budget can afford.

\subsection{Circuit discovery and attribution}
Mechanistic interpretability treats a Transformer \citep{vaswani2017} as a residual stream to which heads and MLPs write \citep{elhage2021}. A circuit is the subset of components causally responsible for a behavior, established by manual analysis \citep{olah2020, olsson2022, wang2023ioi, hanna2023greater, garciacarrasco2024acronym} and then by automated discovery \citep{conmy2023}. Attribution patching scores all components with one backward pass \citep{syed2023eap}, AtP* analyzes its failures \citep{kramar2024atp}, and EAP-IG interpolates between corrupted and clean activations \citep{hanna2024faith}. The MIB standardizes tasks, the node definition and faithfulness metrics \citep{mueller2025mib}. The object produced by discovery is a mask over the parent, evaluated while the parent remains resident. That is appropriate for an explanation, but it does not produce a smaller model, so candidate selectors cannot be compared on the submodel they would ship. Submodel extraction builds that artifact, and this paper changes its unit and its selector.

Attribution and ranking are different problems, because attribution is cheap and local: one backward
pass gives a score for every component, and the score is useful to find candidates. It is not a ranking of the effect of removal, because removal is nonlinear and the gradient is evaluated at the parent. A budget, however, is spent from the bottom of a ranking, so a score that detects but does not order leaves the budget unallocated. The activation-weighted score of Section~\ref{sec:neurons} is the cheap alternative, but its values are layer-local; Section~\ref{sec:selector} shows why that is not enough for a global budget.

\subsection{Structured pruning and global selectors}
Pruning spans unstructured weight removal \citep{frantar2023sparsegpt, sun2023wanda}, structured channel or layer removal \citep{ma2023llmpruner, xia2024sheared, ashkboos2024slicegpt, kim2024shortgpt} and block pruning with distillation \citep{muralidharan2024minitron}. The unit is chosen to match the deployment stack, and evaluation is perplexity or a broad zero-shot suite, which is appropriate for a general capability claim. A task-specific deployment asks how much of one named task survives a realized budget, and a general benchmark averages that task with dozens of others. Activation-aware scores such as Wanda were developed for the general setting, where the calibration corpus is a sample of pretraining-like text and the target is average behavior \citep{sun2023wanda}. The pruning literature therefore knows which units are hardware-friendly and what they cost in general performance, but it does not know which unit preserves a named task at matched realized compute.

Layer-local methods compute a score inside one layer, and for structured pruning they apply the same ratio to every layer. Wanda scores a channel by its weight magnitude times the norm of its input activation, which needs one forward pass over calibration data \citep{sun2023wanda}, and SparseGPT solves a layer-wise reconstruction with a second-order approximation of the loss \citep{frantar2023sparsegpt}. Both are layer-local by construction: the ratio per layer is given, not chosen. Global methods choose which structures to remove across the whole model, which produces a non-uniform profile. LAMP rescales magnitude by the distortion a removal induces, which turns a global threshold into an automatic choice of layer-wise sparsity \citep{lee2020lamp}, and ZipLM removes the structure with the worst loss-versus-speed trade-off in a loop \citep{kurtic2023ziplm}. Gradual schedules beat one-shot removal at high sparsity in the training-based setting \citep{zhu2018prune}, and the iterative variants aim to reproduce that effect without training.

The closest method to ours is GISP \citep{wang2026gisp}, which scores a structure by the first-order term of the loss expansion, sums the element-wise scores within the structure, normalizes by group size, ranks globally, and applies the result over an iterative schedule whose per-step ratio grows linearly. It also defines the task-aligned variant we adopt: for multi-option tasks the loss is the margin between the correct candidate and the distractors, so pruning preserves the decision boundary rather than the likelihood of the correct answer alone. The first-order score predates this family: the product of a weight with the gradient of the loss is the Optimal Brain Damage saliency \citep{lecun1990obd}, and its second-order successor replaces the diagonal term by the inverse Hessian \citep{hassibi1993obs}; movement pruning accumulates the same first-order term along a fine-tuning trajectory \citep{sanh2020movement}. What is new in GISP is not the term but the aggregation and the placement, i.e. a structure score summed over a group and ranked across layers. Their evaluation, however, is perplexity and benchmark averages with most of the evidence at 40 to 50\% sparsity, and their structures are heads and channels under one budget. We ask a different question with the same machinery: whether a task-aligned, global selector changes what a uniform activation-score baseline keeps at the same realized cost, whether the submodel stays specific to its task, and whether it inherits the parent's vulnerability at budgets past the point where benchmark accuracy is usually reported.

\subsection{Task specificity}
Li and Subramani~\cite{li2026circuits} compare ablating a task's own circuit with ablating another task's circuit and find component-level circuits that are consistent but not specific, because they share most MLPs; specificity appears at the neuron level, where circuits are more specific but less stable. Their objects are interventions on the parent, while this paper measures a deployed artifact: a neuron-level cut, materialized and evaluated on a task other than the one it was calibrated on, against a random cut at the same per-layer width. Attribution-guided pruning \citep{vakilzadeh2025attribution} and domain-specific submodels obtained by structured pruning \citep{puccioni2025coding} also select task-relevant units, and neither reports the cross-task matrix that would separate calibration from cheapness.

\subsection{Robustness}
Faumi and Sumanathilaka~\cite{faumi2026failure} report that magnitude-based head pruning can remove a circuit while leaving accuracy intact, and that neuron pruning can invert a mechanism while perplexity ranks the inverted model as less damaged. Sparse models have also been reported to gain robustness as sparsity rises, up to a threshold that depends on the model \citep{jaiswal2023essential}, which is a competing hypothesis for our robustness results. Adversarial robustness of submodels is separate, because attacks transfer from parent to submodel and a submodel can be attacked directly; the difference separates what was inherited from what deletion created \citep{garciacarrasco2024ijcai}. Neither line reports an attack on the submodel and its parent at a matched realized budget on the same examples, which is what this paper measures.

Across these four lines the selector is usually held fixed while the unit changes, or the unit is held fixed while the training objective changes. This paper changes the unit from a head or a block to the MLP neuron, changes the selector with it, and evaluates the artifact on the two properties that matter for deployment: task specificity at the same realized width, and adversarial robustness relative to the parent.

\section{Neuron-level extraction}
\label{sec:method}

\begin{figure}[t]
\centering
\begin{tikzpicture}[font=\scriptsize,>=Latex,
  panel/.style={draw=black!22,fill=black!2,rounded corners=4pt},
  subpanel/.style={draw=black!16,fill=white,rounded corners=3pt},
  header/.style={draw=blue!55!black,fill=blue!55!black!88,rounded corners=3pt,
    inner xsep=6pt,inner ysep=3pt,text=white,font=\scriptsize\bfseries},
  flow/.style={->,thick,draw=black!60},
  nodebox/.style={draw=black!28,fill=white,rounded corners=2.5pt,align=center,
    inner xsep=4pt,inner ysep=3.5pt},
  kept/.style={draw=blue!60!black,fill=blue!16},
  gone/.style={draw=red!65!black,fill=red!14},
  attn/.style={draw=blue!45!black,fill=blue!8},
  card/.style={draw=black!22,fill=white,rounded corners=3pt},
  tealbadge/.style={draw=teal!70!black,fill=teal!10,rounded corners=3pt,align=center,
    inner xsep=4pt,inner ysep=4pt}]

\path[use as bounding box] (0,0) rectangle (17.2,9.2);

\draw[panel] (0.0,0.95) rectangle (4.85,8.70);
\draw[panel] (5.25,0.95) rectangle (12.25,8.70);
\draw[panel] (12.65,0.95) rectangle (17.20,8.70);

\node[header,minimum width=4.35cm] at (2.425,8.70) {1. Iterative Neuron Selection};
\node[header,minimum width=5.60cm] at (8.75,8.70)  {2. Unit \& Physical Weight Slicing};
\node[header,minimum width=4.05cm] at (14.925,8.70){3. Deployment Evaluation};

\draw[subpanel] (0.62,6.45) rectangle (2.52,8.18);
\node[font=\scriptsize\bfseries] at (1.57,7.96) {Parent LLM};
\foreach \yy in {6.60,7.02,7.44}{
  \draw[attn] (0.72,\yy) rectangle ++(0.58,0.32);
  \draw[kept] (1.36,\yy) rectangle ++(1.06,0.32);
  \node[font=\scriptsize] at (1.01,\yy+0.16) {Attn};
  \node[font=\scriptsize] at (1.89,\yy+0.16) {MLP};
}

\node[nodebox,text width=1.80cm,minimum height=1.73cm] (cal) at (3.72,7.315)
  {\textbf{Calibration}\\[2pt]$\mathcal{D}_{\mathrm{cal}}$\\[2pt]32 train\\examples};

\node[nodebox,text width=3.85cm] (loss) at (2.62,5.42)
  {\textbf{Task-margin objective}\\[1.5pt]$\mathcal{L} = \mathcal{L}^{+} - \mathcal{L}^{-}$};

\node[nodebox,text width=3.85cm] (fisher) at (2.62,3.96)
  {\textbf{Fisher-diagonal saliency}\\[1.5pt]$S_c = \frac{1}{3d}\sum_{w \in c} w^2 \hat{h}_{ww}$};

\node[nodebox,text width=3.85cm] (rank) at (2.62,2.48)
  {\textbf{Global cross-layer ranking}\\[1.5pt]sets per-layer widths $\rho_\ell$};

\draw[flow] (1.57,6.45) -- (1.57,5.96);
\draw[flow] (3.72,6.45) -- (3.72,5.96);
\draw[flow] (2.62,4.88) -- (2.62,4.54);
\draw[flow] (2.62,3.38) -- (2.62,3.02);

\draw[flow,rounded corners=4pt,draw=blue!55!black]
  (rank.west) -- (0.28,2.48) -- (0.28,7.32) -- (0.62,7.32);
\node[font=\scriptsize,text=blue!55!black,align=center] at (2.425,1.42)
  {\textbf{31 steps:} zero lowest $\Delta\rho$, re-score};

\draw[flow,line width=1.1pt] (4.85,4.80) -- (5.25,4.80);

\draw[subpanel] (5.48,6.55) rectangle (12.02,8.18);
\node[font=\scriptsize\bfseries,anchor=west] at (5.64,7.92) {Prior unit: whole MLP block};
\foreach \i/\removed in {0/0,1/1,2/0,3/1}{
  \pgfmathsetmacro{\bx}{5.64+\i*0.86}
  \draw[attn] (\bx,7.30) rectangle ++(0.74,0.34);
  \node[font=\scriptsize] at (\bx+0.37,7.47) {Attn};
  \ifnum\removed=1
    \draw[gone] (\bx,6.80) rectangle ++(0.74,0.42);
    \draw[red!70!black,line width=0.7pt] (\bx+0.08,6.86) -- (\bx+0.66,7.16);
    \draw[red!70!black,line width=0.7pt] (\bx+0.08,7.16) -- (\bx+0.66,6.86);
  \else
    \draw[kept] (\bx,6.80) rectangle ++(0.74,0.42);
    \node[font=\scriptsize] at (\bx+0.37,7.01) {MLP};
  \fi
}
\node[align=left,anchor=west,text width=2.70cm] at (9.14,7.15)
  {\textbf{50\% blocks removed}\\(34.85\% FLOPs)\\\textcolor{red!65!black}{all-or-nothing (fails)}};

\draw[subpanel] (5.48,1.22) rectangle (12.02,6.28);
\node[font=\scriptsize\bfseries,anchor=west] at (5.64,6.00)
  {This work: MLP neuron (50\% = 34.85\% FLOPs)};

\node[font=\scriptsize\bfseries] at (6.62,5.50) {Weight slicing};
\node[anchor=east,font=\scriptsize] at (6.26,4.90) {$W_{\mathrm{gate}}$};
\foreach \r/\rem in {0/0,1/1,2/0,3/1}{
  \pgfmathsetmacro{\ry}{4.54+\r*0.18}
  \ifnum\rem=1
    \draw[gone] (6.30,\ry) rectangle ++(0.96,0.15);
    \draw[red!65!black,densely dashed] (6.32,\ry+0.075) -- (7.24,\ry+0.075);
  \else
    \draw[kept] (6.30,\ry) rectangle ++(0.96,0.15);
  \fi
}
\node[anchor=east,font=\scriptsize] at (6.26,3.88) {$W_{\mathrm{up}}$};
\foreach \r/\rem in {0/0,1/1,2/0,3/1}{
  \pgfmathsetmacro{\ry}{3.52+\r*0.18}
  \ifnum\rem=1
    \draw[gone] (6.30,\ry) rectangle ++(0.96,0.15);
    \draw[red!65!black,densely dashed] (6.32,\ry+0.075) -- (7.24,\ry+0.075);
  \else
    \draw[kept] (6.30,\ry) rectangle ++(0.96,0.15);
  \fi
}
\node[anchor=east,font=\scriptsize] at (6.26,2.62) {$W_{\mathrm{down}}$};
\foreach \c/\rem in {0/0,1/1,2/0,3/1}{
  \pgfmathsetmacro{\cx}{6.30+\c*0.24}
  \ifnum\rem=1
    \draw[gone] (\cx,2.14) rectangle ++(0.20,0.96);
    \draw[red!65!black,densely dashed] (\cx+0.10,2.17) -- (\cx+0.10,3.07);
  \else
    \draw[kept] (\cx,2.14) rectangle ++(0.20,0.96);
  \fi
}
\node[align=center,text width=1.80cm] at (6.52,1.62) {Delete rows \&\\matching cols};

\draw[flow] (7.32,3.70) -- (7.64,3.70);

\node[font=\scriptsize\bfseries] at (8.72,5.50) {Per-layer widths};
\draw[black!40] (7.74,2.42) -- (9.68,2.42);
\draw[black!40] (7.74,2.42) -- (7.74,5.08);
\foreach \l/\h in {0/2.05,1/2.30,2/2.18,3/1.88,4/1.38,5/0.96,6/0.66,7/0.48}{
  \pgfmathsetmacro{\bx}{7.84+\l*0.225}
  \draw[kept] (\bx,2.42) rectangle ++(0.16,\h);
}
\node[font=\scriptsize,anchor=west] at (7.76,2.15) {early};
\node[font=\scriptsize,anchor=east] at (9.68,2.15) {late};
\node[align=center,text width=2.05cm] at (8.72,1.62) {Wide early layers,\\thin late layers};

\draw[flow] (9.74,3.70) -- (10.04,3.70);

\node[tealbadge,text width=1.68cm,minimum height=3.45cm] (ckpt) at (11.00,3.70)
  {\textbf{Standalone}\\\textbf{dense}\\\textbf{checkpoint}\\[6pt]
   No parent\\No masks\\[6pt]
   Config edit\\or 30-line\\loader};

\draw[flow,line width=1.1pt] (12.25,4.80) -- (12.65,4.80);

\draw[card] (12.88,6.25) rectangle (16.98,8.18);
\node[font=\scriptsize\bfseries,anchor=west] at (13.06,7.92) {Coverage \& Frontier};
\draw[black!45] (13.08,6.55) -- (14.22,6.55);
\draw[black!45] (13.08,6.55) -- (13.08,7.58);
\draw[black!45,densely dashed] (13.08,7.38) -- (14.20,7.38);
\draw[blue!65!black,thick] (13.10,7.50) -- (13.45,7.48) -- (13.80,7.34) -- (14.16,6.88);
\draw[teal!70!black,thick,densely dotted] (13.10,7.42) -- (13.45,7.26) -- (13.80,6.98) -- (14.16,6.65);
\node[align=left,anchor=west,text width=2.50cm] at (14.34,7.06)
  {4 tasks, 3 families\\+ 27B scaling test\\95\% retention bar};

\draw[card] (12.88,3.74) rectangle (16.98,5.88);
\node[font=\scriptsize\bfseries,anchor=west] at (13.06,5.62) {Task Specificity};
\foreach \r in {0,1,2,3}{
  \foreach \c in {0,1,2,3}{
    \pgfmathsetmacro{\mx}{13.10+\c*0.27}
    \pgfmathsetmacro{\my}{5.08-\r*0.27}
    \ifnum\r=\c
      \draw[blue!65!black,fill=blue!55!black!70] (\mx,\my) rectangle ++(0.24,0.24);
    \else
      \draw[black!25,fill=blue!10] (\mx,\my) rectangle ++(0.24,0.24);
    \fi
  }
}
\node[align=left,anchor=west,text width=2.50cm] at (14.34,4.68)
  {$4\times 4$ cross-task\\calibration matrix\\vs. random floor};

\draw[card] (12.88,1.22) rectangle (16.98,3.36);
\node[font=\scriptsize\bfseries,anchor=west] at (13.06,3.10) {Adversarial Robustness};
\draw[black!45] (13.08,1.52) -- (14.22,1.52);
\draw[black!55,fill=black!22]   (13.18,1.52) rectangle ++(0.18,0.88);
\draw[blue!60!black,fill=blue!22] (13.38,1.52) rectangle ++(0.18,0.72);
\draw[black!55,fill=black!22]   (13.68,1.52) rectangle ++(0.18,1.02);
\draw[blue!60!black,fill=blue!22] (13.88,1.52) rectangle ++(0.18,0.52);
\node[align=left,anchor=west,text width=2.50cm] at (14.34,2.16)
  {White-box GCG\\suffix attacks\\vs. parent model};

\draw[kept] (2.20,0.26) rectangle ++(0.32,0.26);
\node[anchor=west] at (2.62,0.39) {Kept channel / MLP block};

\draw[gone] (7.20,0.26) rectangle ++(0.32,0.26);
\draw[red!70!black,line width=0.6pt] (7.24,0.30) -- (7.48,0.48);
\draw[red!70!black,line width=0.6pt] (7.24,0.48) -- (7.48,0.30);
\node[anchor=west] at (7.62,0.39) {Removed channel / MLP block};

\draw[attn] (12.75,0.26) rectangle ++(0.32,0.26);
\node[anchor=west] at (13.17,0.39) {Intact attention sublayer};

\end{tikzpicture}
\caption{Overview of the neuron-level submodel extraction pipeline. Stage~1 scores all MLP channels in
the parent model from per-example gradients of a task-margin loss, ranks them globally across layers,
and iterates 31 times by zeroing the lowest-ranked channels and re-scoring. Stage~2 contrasts coarse
whole-block deletion with physical neuron slicing, which removes matching rows of $W_{\mathrm{gate}}$
and $W_{\mathrm{up}}$ and columns of $W_{\mathrm{down}}$ to produce non-uniform layer widths and a
standalone dense checkpoint requiring neither the parent model nor runtime masks. Stage~3 evaluates the
resulting submodels on accuracy coverage and compute frontiers, cross-task specificity, and white-box
adversarial robustness.}
\label{fig:pipeline}
\end{figure}
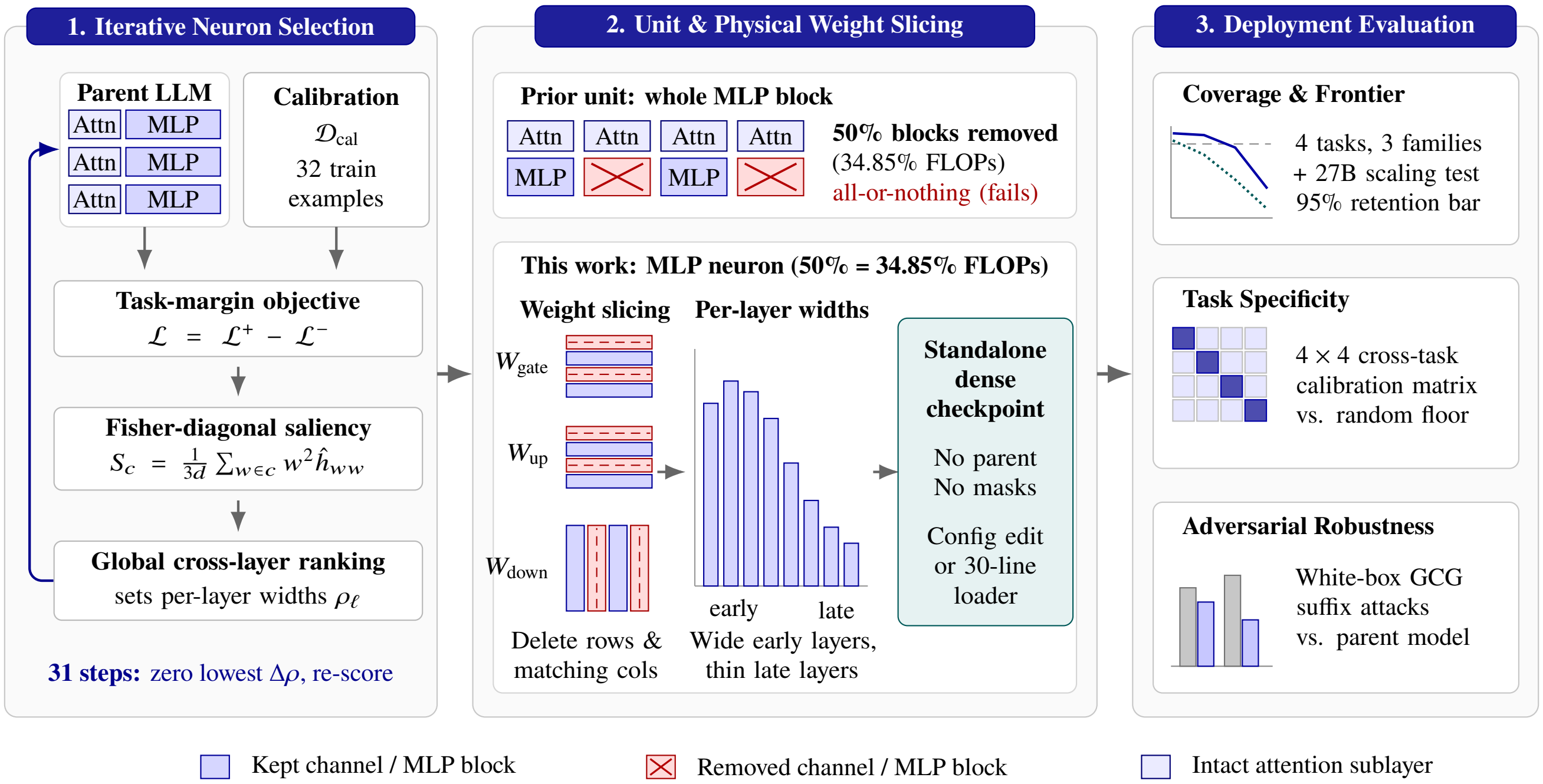

The previous method selects components, and the method we adopt selects MLP neurons. The \emph{unit} is
what can be removed, the \emph{score} ranks the units that remain, the \emph{profile} distributes the
budget across layers, the \emph{schedule} sequences the cuts, and a \emph{selector} combines a score, a
profile and a schedule. Figure~\ref{fig:pipeline} summarizes the pipeline.

\subsection{Problem formulation and the MLP neuron unit}
\label{sec:units}

\paragraph{Previous component-level method}
\label{sec:previous-method}

In previous work, we extracted a task-specific submodel by deleting components and saving the surviving
weights as a standalone checkpoint \citep{garciacarrasco2025aaai}. The unit is the component, an attention
head or an entire MLP block. Whether MLP blocks were
pruned was a hyperparameter, so the smallest removable object was a whole sublayer.

The criterion is a divergence from the parent, with components visited in reverse layer order. At step
$t$, the current submodel $g_t$ is modified by ablating component $c$, setting its output to zero or to its
mean activation over a patching split $\mathcal{D}_a$, giving $g'_t$. Both $g'_t$ and $g_t$ are compared
with the parent $f$ on a validation split $\mathcal{D}_v$, and the increase in divergence,
\begin{equation}
\Delta_c \;=\; \mathrm{KL}\bigl(f \,\|\, g'_t\bigr) - \mathrm{KL}\bigl(f \,\|\, g_t\bigr)
\label{eq:previous-criterion}
\end{equation}
measures how much the submodel depends on $c$. If $\Delta_c$ does not exceed a threshold $\alpha$, the
component is deleted and traversal continues from the modified model; otherwise it is kept.

Three properties matter here, and the first is that the number of surviving components is an output of $\alpha$ rather than a chosen
budget. The divergence covers the full next-token distribution, so it rewards reproducing the parent,
including its errors. And each candidate is scored once, so later decisions see earlier deletions but
nothing is re-scored. At the component unit the search is affordable, because the cost grows with the
156 components on GPT-2 Small (144 attention heads and 12 MLP blocks).
Table~\ref{tab:previous-vs-neuron} collects the differences.

\begin{table}[t]
\centering
\small
\caption{The previous method and the method we adopt. The last column names the subsection that justifies
the change. The artifact construction is the only element carried over unchanged.}
\label{tab:previous-vs-neuron}
\setlength{\tabcolsep}{4pt}
\begin{tabularx}{\linewidth}{@{}l >{\raggedright\arraybackslash}p{3.05cm} >{\raggedright\arraybackslash}p{3.05cm} >{\raggedright\arraybackslash}X@{}}
\toprule
Aspect & Previous method & This paper & Reason \\
\midrule
Unit & attention head, or whole MLP block & MLP channel &
a channel submodel can spend the budget inside a layer, from nothing to the whole layer, while a block submodel
cannot (\ref{sec:previous-unit}) \\
Objective & divergence from the parent's next-token distribution & margin over the task's candidates &
fidelity also reproduces the parent's errors, while the margin's zero crossing is accuracy
(\ref{sec:objective}) \\
Stopping & threshold $\alpha$ on the divergence increase & fraction of channels, reported as realized
FLOPs & $\alpha$ is a tolerance, not a compute statement, and it does not transfer across models
(\ref{sec:budget}) \\
Score & the measured divergence increase itself & Fisher saliency of the margin &
exact measurement needs one forward pass per candidate, which the channel unit cannot afford
(\ref{sec:selector}) \\
Profile & one tolerance applied to every component & one global ranking across layers &
the previous method has no cross-layer budget: each component passes or fails the same tolerance
(\ref{sec:separate}) \\
Schedule & a single sweep, each candidate scored once & 32 nested steps, re-scored after each cut &
the estimator we can afford is a local linearization, so it is stale after the first cut
(\ref{sec:schedule}) \\
Artifact & delete, materialize, reload without the parent & unchanged &
inherited from the previous work \\
\bottomrule
\end{tabularx}
\end{table}

\paragraph{Why the unit changes}
\label{sec:previous-unit}

A deployment budget is a fraction of inference compute, so the unit has to be able to spend it. At
128-token passes, the MLP blocks are 69.7\% of the forward FLOPs of Llama-3.1-8B and 60.8\% of Qwen3-4B
(Table~\ref{tab:setup}).

An MLP block is a residual branch, so deleting it sets its output to zero for every input and loses a
rank-$d_{\mathrm{ff}}$ contribution at every token position. Deleting a fraction $f$ of the channels
keeps a rank-$(1-f)d_{\mathrm{ff}}$ projection, and the survivors write on every input. A block deletion
is therefore all-or-nothing on 2.18\% of the model's arithmetic, which Section~\ref{sec:block} compares at
the matched budget.

A channel submodel has 458{,}752 candidates on
Llama-3.1-8B, which are 32 layers of 14{,}336 channels, and the schedule re-scores the model after each
cut. An exact selector that ablated one candidate at a time would need one forward pass per candidate per
step, at most $1.4\times10^{7}$ over the 31 removals. The score we adopt ranks all candidates from
per-example gradients, so the whole schedule costs 992 per-example backward passes.

The unit is the individual MLP neuron, and a decoder-only Transformer with $L$ blocks and $H$ query heads
computes each block as
\begin{equation}
x_{l+1} = x_l + \sum_{j=1}^{H} h_{l,j}(x_l) + m_l(x_l),
\label{eq:residual}
\end{equation}
where $h_{l,j}$ is head $j$ and $m_l$ is the MLP. A neuron is the $j$-th hidden channel of the gated MLP,
\begin{equation}
m_l(x) = W_{\mathrm{down}}\, \bigl(\sigma(W_{\mathrm{gate}} z) \odot W_{\mathrm{up}} z\bigr),
\qquad z = \mathrm{LN}(x),
\label{eq:mlp}
\end{equation}
where $\sigma$ is the gated activation, the SiLU in all three models here; $W_{\mathrm{gate}}, W_{\mathrm{up}}
\in \mathbb{R}^{d_{\mathrm{ff}} \times d}$ and $W_{\mathrm{down}} \in \mathbb{R}^{d \times d_{\mathrm{ff}}}$,
with $d$ the model width. Deleting a neuron removes row $j$ of $W_{\mathrm{gate}}$ and $W_{\mathrm{up}}$ and column $j$ of
$W_{\mathrm{down}}$, so width and arithmetic shrink by one. We use \emph{neuron} and \emph{channel}
interchangeably.

The channel unit applies to the MLP only, so every submodel keeps all attention matrices. We restrict it
there because the MLP blocks are 69.7\% of Llama's forward FLOPs and 60.8\% of Qwen3-4B's at these
sequence lengths, while attention's share grows quadratically with context. The restriction reflects where
the compute of these tasks sits, not the scope of the method.

\subsection{Iterative Fisher-diagonal selection}
\label{sec:selector}

The score has to rank 458{,}752 channels by the cost of their removal, without a forward pass per
candidate, and its values must be comparable across layers. Exact ablation with the task loss fails the
second requirement, because it costs a forward pass per candidate, which Section~\ref{sec:previous-unit}
showed is unaffordable at the channel unit.

\paragraph{Task-margin objective}
\label{sec:objective}

For a multi-option task with one correct candidate $y^{+}$ and a set of distractors $Y^{-}$, the selection
loss on a calibration set $\mathcal{D}$ is a margin,
\begin{equation}
\mathcal{L}(\mathcal{D};\theta) \;=\; \mathcal{L}^{+}(\mathcal{D};\theta) \;-\; \mathcal{L}^{-}(\mathcal{D};\theta),
\label{eq:margin}
\end{equation}
where $\mathcal{L}^{+}$ is the negative log-likelihood of the correct candidate and $\mathcal{L}^{-}$ the
mean over the distractors. Accuracy is the fraction of examples whose margin is positive, so the selection
objective and the reported metric share a zero crossing. We do not use the divergence to the parent,
because a submodel can reproduce the parent's distribution and still be worth deploying, or preserve
accuracy while changing the distribution. The reported metric scores the strongest distractor while the
selection loss averages over all distractors, so the two definitions differ; we keep the mean because it
is the published form and a maximum is noisier.
Section~\ref{sec:ablations} and Table~\ref{tab:ablation} report the comparison against plain
cross-entropy, including the hard-negative and layer-exclusion variants.

\paragraph{Activation baseline and Fisher-diagonal score}
\label{sec:neurons}

The cheap neuron-level score is an activation-weighted weight magnitude in the Wanda family
\citep{sun2023wanda},
\begin{equation}
s_{l,j} = \bigl\| W_{\mathrm{down}}[:,j] \bigr\|_2 \cdot \frac{1}{|\mathcal{D}|}\sum_{x \in \mathcal{D}} |h_{l,j}(x)|,
\label{eq:wanda}
\end{equation}
where $h_{l,j}$ is the down-projection input and $\mathcal{D}$ is a 32-example calibration split from the
task's own training data. It costs one forward pass but it is layer-local, ranking channels inside a layer
in a unit that does not compare layers. A global ranking asks the score to compare layers, and activation
magnitude measures how strongly a channel fires rather than what its removal costs.

The score we adopt is the second-order diagonal, which estimates the increase in the loss directly.
Removing the channel's weights changes the loss by
$\Delta \mathcal{L} \approx \sum_w g_w \Delta w_w + \frac{1}{2}\sum_w h_{ww} (\Delta w_w)^2$; with
$\Delta w_w = -w_w$ and the diagonal Hessian approximated by the empirical Fisher, the second-order term
gives the saliency
\begin{equation}
S_c \;=\; \frac{1}{3 d_{\mathrm{model}}} \sum_{w \in c} w^2 \, \hat{h}_{ww},
\qquad
\hat{h}_{ww} \;=\; \frac{1}{|\mathcal{D}|}\sum_{x \in \mathcal{D}}
\left(\frac{\partial \mathcal{L}(x)}{\partial w}\right)^2 ,
\label{eq:fisher}
\end{equation}
where $c$ is the set of $3 d_{\mathrm{model}}$ weights of the channel and the common divisor does not
change the ranking. This is the diagonal of the Optimal Brain Damage
saliency \citep{lecun1990obd}, with the Hessian replaced by its Gauss-Newton approximation. The empirical
Fisher of the margin is a Gauss-Newton-style saliency rather than the Fisher information of a likelihood,
so we use it only as a ranking score. The second moment is computed from
per-example gradients, since the square of a batch-mean gradient is $(\mathbb{E}\,g)^2$ and not
$\mathbb{E}[g^2]$. The whole schedule costs 992 per-example
backward passes at each of the 31 removal steps, against the
$1.4\times10^{7}$ forward passes of exact ablation. Alternative cross-layer normalizations and grouped
OBS are evaluated in Section~\ref{sec:ablations} and Table~\ref{tab:ablation}.

\paragraph{Global allocation}
\label{sec:separate}

The score ranks channels; the allocation decides how much width each layer gives up, and a uniform
selector fixes that profile by construction, since the same fraction leaves every layer whatever the
task needs. A global selector ranks all channels together, so the profile is an output of the score rather than a
parameter of the method; for a separable approximation of the loss, cutting the lowest scores is the
greedy solution to the budget allocation, and the schedule re-solves it after each cut. The allocation
and the score are read as one decision, because the profile is the score's cross-layer scale. A globally
allocated submodel has no single intermediate size, so it needs the 30-line loader of
Section~\ref{sec:materialize} rather than one configuration value. The uniform variant is the
config-expressible control.

\paragraph{Iterative schedule}
\label{sec:schedule}

At step $k$ of $N$ steps the target ratio is
\begin{equation}
\rho_k = \frac{k-1}{N-1}\,\rho ,
\label{eq:schedule}
\end{equation}
so the first step only measures, and each later step removes the same number of channels. The removed set
at step $k$ is the $\rho_k$ fraction of the eligible channels with the lowest scores. Zeroing a channel
is equivalent to deleting it, because the activation of a zeroed
channel is zero and the gated nonlinearity maps zero to zero, so the trajectory is exact and the final
submodel is materialized by slicing once at the end. A 32-step schedule has one step that removes nothing,
so a full run performs 31 removals.

The schedule is iterative because the score is a local approximation, evaluated at the current model;
after a cut the remaining channels sit in a different model and their scores change, so re-scoring keeps
later decisions consistent. The removal order is nested, so one run to the largest
budget yields the whole curve, and every intermediate submodel is a prefix of that order. A prefix differs
from a run targeted at that budget, because the per-step ratio depends on the target; we read curve points
as prefixes and use separately targeted submodels where the distinction matters.

\subsection{Realized-FLOP budget and weight materialization}
\label{sec:materialize}

\paragraph{Realized-FLOP budget}
\label{sec:budget}

The budget is a fraction of the MLP channels, reported as realized FLOPs recomputed from the surviving
weights rather than from the submodel's configuration. A fraction $f$ of the channels saves $f$ times the
MLP share of the forward pass, which is 69.7\% on Llama-3.1-8B and 60.8\% on Qwen3-4B, so 50\% of the
channels is 34.85\% of the FLOPs on Llama and 30.38\% on Qwen. We report the realized fraction, because
nominal channels and realized compute differ by a factor of 1.43 on Llama. The budget is a method parameter, unlike the previous threshold, because a deployment states the compute
it can afford and the selector spends it. Every layer is eligible in the main experiments; the layer-exclusion
ablations of the GISP evaluation, which leave the first three layers and the last layer ineligible, are
reported in Section~\ref{sec:ablations}.

\paragraph{Materialization, parity check and metrics}

A neuron submodel slices the three matrices and, when the profile is uniform, rewrites
\code{intermediate\_size} to $d_{\mathrm{ff}}-k$ and reloads with no module swap. When the profile is
chosen per layer the widths differ, so the slices are installed by a small thirty-line module that gives
each MLP three projections of the layer's own width. The submodel is built by zero deletion only: no bias
is kept over the removed channels and no weight is updated. Parameters are counted from the submodel, so a neuron
submodel at width $w$ has $3Ldw$ MLP parameters instead of $3Ld\,d_{\mathrm{ff}}$, and at 50\% of neurons
on Llama the submodel has 5.21B parameters.

The submodels are checked in float32, because bfloat16 is not precise enough. All
dense-family submodels are materialized as standalone checkpoints; the 27B scale check is the exception,
evaluated as a masked parent (Section~\ref{sec:scale27}). An identity submodel built through the same path is bitwise identical
to the parent, with a maximum absolute logit difference of 0.0 over 16 examples and top-1 agreement 1.000.
A submodel at 50\% of the channels, compared against the parent whose removed channels are zeroed rather
than sliced, differs by $6.4\times10^{-5}$ on a logit scale of 24.8, with top-1 agreement 1.000 and a
maximum margin difference of $3.6\times10^{-5}$; the same comparison in bfloat16 differs by 0.375 on a
scale of 24.8. The removal itself moves the logits by 7.5 in maximum absolute difference and changes the
top-1 token on one example in sixteen.

The primary metric is the margin, the log-probability of the correct answer minus the largest incorrect
log-probability, and accuracy is the fraction of positive margins. Every proportion reports a Wilson 95\%
interval \citep{wilson1927}; the tables report point estimates, and the text gives
intervals where a comparison turns on them. Paired comparisons use examples on which both variants are
defined. The margin is more informative than accuracy on the parent but not comparable across submodels,
so a result reports accuracy, margin and realized compute together.

\section{Experimental setup}
\label{sec:setup}
Table~\ref{tab:setup} summarizes the models and evaluation slices; the rest of this section gives the
details.

\subsection{Models and tasks}
\label{sec:models}
The primary model is Llama-3.1-8B \citep{grattafiori2024llama}: 32 layers, 32 query and 8 key-value
heads, $d=4096$, $d_{\mathrm{ff}}=14336$, 8.03B parameters. It is one of the MIB models and is also the
model used in the specificity study that motivates our task analysis \citep{mueller2025mib, li2026circuits}.
The first additional model family is Qwen3-4B \citep{qwen2025}: 36 layers, 32/8 heads, $d=2560$,
$d_{\mathrm{ff}}=9728$, 4.02B parameters. The second is Mistral-7B-v0.3 \citep{jiang2023mistral}: 32
layers, 32/8 heads, $d=4096$, $d_{\mathrm{ff}}=14336$, 7.25B parameters, which is the same shape as
Llama-3.1-8B and therefore removes the same fraction of FLOPs for the same fraction of neurons, at an
MLP share of 69.7\%.

The scaling test is Qwen3.8-27B\footnote{Checkpoint: \texttt{Qwen/Qwen3.8-27B} on the Hugging Face Hub.}: 64 layers, 24/4 heads, $d=5120$, $d_{\mathrm{ff}}=17408$,
27.36B parameters, of which 17.11B are in the MLP. It is a post-trained vision-language model with
16 full-attention and 48 linear-attention layers; its text stack is the one we extract. We extract a
single 50\% IOI submodel from it, to test whether the method scales beyond 8B parameters, and do not
measure the specificity matrix or the attack on it.

Our four tasks are the MIB suite \citep{mueller2025mib}: IOI, arithmetic addition, copy-colors and
ARC-Easy. IOI is scored by the logit difference between the indirect object and the subject on 128
examples. Arithmetic addition is an eight-way word problem whose candidates are the true label and MIB's
seven counterfactuals, scored by the mean per-token log-probability; three of the first 128 records are
dropped, leaving 125. Copy-colors is a two-way multiple-choice task on all 50 records. ARC-Easy is a
four-way science task on the first 128 of 1,188 records. Parent accuracies on Llama are 1.000, 0.952,
0.980 and 0.914. The copy-colors interval at 0.980 spans 0.895 to 0.996, so a difference of two examples
is within sampling error. The ARC full split has 1,188 records; the baseline, the component configuration and
the specificity matrix are measured on the 128-item slice, and the ARC-Easy Fisher curve is also measured
on the full split. The parents of the additional model families are 1.000, 0.952, 1.000 and 0.953 on
Qwen3-4B and 1.000, 0.968, 0.820 and 0.867 on Mistral-7B-v0.3.

\begin{table}[t]
\centering
\small
\caption{Models and evaluation slices. The MLP share converts a fraction of neurons into a fraction of
analytic FLOPs. Parent accuracy is the Llama-3.1-8B row; the parents of the additional model families
are given in the text. The 27B row is the scaling test, and its MLP share is not reported because the
analytic FLOPs count used for the other rows does not cover its 48 linear-attention layers.}
\label{tab:setup}
\setlength{\tabcolsep}{3pt}
\begin{tabularx}{\linewidth}{@{}l r r c r r X@{}}
\toprule
Model & Params & Layers & Heads (q/kv) & $d_{\mathrm{ff}}$ & MLP share & Role \\
\midrule
Llama-3.1-8B & 8.03B & 32 & 32/8 & 14{,}336 & 69.7\% & primary \\
Qwen3-4B & 4.02B & 36 & 32/8 & 9{,}728 & 60.8\% & additional family \\
Mistral-7B-v0.3 & 7.25B & 32 & 32/8 & 14{,}336 & 69.7\% & additional family \\
Qwen3.8-27B & 27.36B & 64 & 24/4 & 17{,}408 & n/a & scaling test \\
\bottomrule
\end{tabularx}

\vspace{4pt}
\begin{tabular}{@{}l l r r@{}}
\toprule
Task & Format & $n$ / total & Parent acc. \\
\midrule
IOI & two-name completion & 128 / 128 & 1.000 \\
Arithmetic addition & 8-way word problem & 125 / 128 & 0.952 \\
Copy-colors & 2-way MCQA & 50 / 50 & 0.980 \\
ARC-Easy & 4-way MCQA & 128 / 1{,}188 & 0.914 \\
\bottomrule
\end{tabular}
\end{table}

\subsection{Protocol}
\label{sec:protocol}
The tasks, the models, the materialization and the evaluation slices are fixed for every configuration:
four tasks (IOI, arithmetic addition, copy-colors and ARC-Easy), Llama-3.1-8B as the primary model with
Qwen3-4B and Mistral-7B-v0.3 as additional families, Qwen3.8-27B as the scaling test, and test slices of
128, 125, 50 and 128 items respectively, with the full 1,188-record ARC split available for the curve of
the global configuration. What changes between configurations is the unit or the selector.

\paragraph{Calibration comes from the train split} A task-aligned selector needs data that carries
the task, and the evaluation slices must stay untouched, so every score, allocation and threshold is
computed on the task's training split: the arithmetic and ARC training sets, 110 copy-color examples,
and a synthetic IOI generator that can produce any number. The per-step
calibration batch is 32 examples. A calibration sample is one random subset of those training examples,
taken with a fixed seed.
Unless stated otherwise we use one calibration sample, seed 0, for every configuration in this paper; the
spread between calibration samples is therefore a limitation, not a measured interval, and all intervals
below cover evaluation examples only.

\paragraph{The budget is counted in channels and reported in FLOPs} A fraction $f$ of the MLP
channels is removed, which for a uniform profile is a width of $(1-f)\,d_{\text{ff}}$ in every
layer and for a global profile is a per-layer width that the selector chooses. The realized saving
is $f$ times the MLP share of the forward pass, 69.7\% on Llama-3.1-8B at these sequence lengths
and 60.8\% on Qwen3-4B, so 50\% of the channels is 34.85\% of the FLOPs on Llama and 30.38\% on Qwen.
Every reported row includes the realized fraction, never the target alone. The Llama sweep uses nine
fractions, 10 to 90\% in steps of ten, realized as 6.97 to 62.74\% of FLOPs; the additional model
families use the same nine fractions. Realized FLOPs are computed from the surviving weights at a
128-token pass, never from the submodel's configuration; embeddings are excluded and we do not claim
wall-clock speed.

\paragraph{One trajectory yields the curve} The schedule removes a fixed number of channels per
step and recomputes the scores on the pruned model, so the removal order is a single sequence and
every intermediate submodel is a prefix of it. Curve points are prefixes, not independent runs, which
means the curve measures the method's own trajectory and the submodels are nested by construction.
A prefix is not the same submodel as a run targeted at that fraction, because the per-step ratio depends on
the target; we therefore use separately targeted submodels for the 50\% cells of
Tables~\ref{tab:block} and~\ref{tab:matrix50}, and read the curve as a trajectory.

\paragraph{The smallest working submodel} For each task we report the largest removal that still keeps
95\% of the parent's accuracy, read off the measured fractions of the sweep and not interpolated
between them: the frontier is the last grid point that passes, so it includes the width of one budget
step and the interval of the cell that defines it. The criterion is proportional, so it means the same
thing on a task whose parent is saturated and on one whose parent is not, and the resulting submodel is
materialized and shipped as a standalone artifact.

\subsection{Budgets, slices and controls}
\label{sec:budgets}
The component variant bypasses whole MLP sublayers by residual passthrough. One block is 2.18\% of
the forward pass; we measured 4 and 16 of the 32 blocks, which realizes 8.71\% and 34.85\% of the FLOPs,
and there is no measured point between them. The neuron variant at 34.85\% removes 50\% of the
channels, either uniformly from every layer or with a per-layer profile chosen by the global ranking. The
two configurations are compared at the same realized 34.85\%.

Three controls support the argument, and the first is a random neuron mask at the matched per-layer
widths, which gives the floor for the channel cut under the global profile. A wrong-task calibration
applies each task's score to the other three tasks, which is the $4\times4$ matrix of Section~\ref{sec:specificity}.
The activation-weighted uniform baseline is the third: it is evaluated under the same protocol, and
every configuration is compared against it at the same realized budget. The selection and evaluation
slices are disjoint, since every score is calibrated on the task's training examples and every reported
accuracy is on the test slice of Table~\ref{tab:setup}.

\subsection{The attack protocol}
\label{sec:attacks-protocol}
The white-box attack is GCG \citep{zou2023gcg} with a 20-token suffix initialized as 20 repetitions of
\code{!}, a candidate batch of 16, top-$k$ 64, and 2, 4 or 8 optimization steps, which we report as 32, 64
and 128 candidate passes on the victim; the gradient pass is counted separately. The attack success rate
(ASR) is the fraction of non-floor examples that break, where a non-floor example has a positive clean
logit difference and the initialized suffix does not already break it. The suffix breaks 8 of the 30
parent examples and 18 of the 100 before optimization, so the unconditional parent rate is 0.800 in both
samples; the corrected rate removes those examples, and the paired tests use the examples that are
non-floor for both configurations. The pass budget is varied from 32 to 128 so that a budget artifact
can be separated from an attack cost.

The attack ran first on Llama-3.1-8B with 30 IOI examples that the parent solves, with the example index
as the seed. Both the 30-example sample size and the equivalence criterion, an absolute difference of at
most 10 percentage points in attack success rate at every budget together with $p>0.05$ on the paired
test, were fixed before that attack was run. The 100-example Llama extension and the Qwen3-4B and
Mistral-7B-v0.3 evaluations were added afterwards, use the first 100 IOI examples, and keep the same
suffix, budgets and scoring rules. No adaptive attack is run, so every robustness statement is
conditional on a non-adaptive adversary.

\section{Accuracy at a fixed realized budget}
\label{sec:coverage}
The neuron unit is justified only if it keeps more of the task than the component unit at the same
cost, and the cost is only useful if it can be spent at a fraction a deployment chooses. We compare the
two units at 34.85\% of the FLOPs and then compare the score, allocation, schedule and objective at that
same budget.

\subsection{Why the previous unit stops at this budget}
\label{sec:block}
Table~\ref{tab:block} reports the comparison. The component submodel bypasses 16 of the 32 MLP sublayers
with a task-scored selection and realizes the same 34.85\% of the FLOPs as removing half of the MLP
channels. It keeps 65 of 128 IOI examples, 6 of 125 arithmetic examples, 21 of 50 copy-colors examples
and 67 of 128 ARC-Easy examples. The neuron submodel at the same cost keeps 1.000 on IOI, 0.960 on
arithmetic addition, 0.960 on copy-colors and 0.836 on ARC-Easy. Arithmetic addition falls to 0.048,
copy-colors to 0.420 and IOI to 0.508, which are the accuracies of a submodel that has lost the sublayer
the task uses.

The component unit cannot express a finer budget. One MLP block is 2.18\% of the forward pass, so the
block variant can be measured at 4 or 16 of the 32 blocks, which is 8.71\% or 34.85\% of the FLOPs, and
there is no measured point between them. At the lower point the component submodel is still viable:
IOI, copy-colors and ARC-Easy stay at 1.000, 0.960 and 0.914 and arithmetic addition falls to 0.808.
The collapse belongs to the budget this paper targets, not to the component unit in general, so it is a
budget effect rather than a property of the unit.

The component submodel instantiates the previous unit at a matched realized budget, selecting whole
sublayers by the task-scored criterion and deleting them by residual passthrough, and the neuron submodel
is a strict deletion of its parent at the same cost. The neuron row is the submodel that the rest of the
paper evaluates.

\begin{table}[t]
\centering
\small
\caption{The previous component unit and the neuron unit at the same realized budget, on Llama-3.1-8B
and the slices of Table~\ref{tab:setup}: 128 IOI items, 125 arithmetic items, 50 copy-colors items and
128 ARC-Easy items. The component submodel bypasses 16 of the 32 MLP sublayers by residual passthrough, with
the selection scored on the task, for a realized saving of 34.85\% of the FLOPs. It is an instantiation
of the previous component unit at the same realized cost as the 50\% neuron cut, not a reproduction of
the previous threshold sweep. The neuron submodel removes 50\% of the MLP channels under the global Fisher
selector of Section~\ref{sec:method}. The parent row is measured in the same runs.}
\label{tab:block}
\setlength{\tabcolsep}{4pt}
\begin{tabular}{@{}l c c c c c@{}}
\toprule
Unit & FLOPs saved & IOI & Arithmetic & Copy-colors & ARC-Easy \\
\midrule
Parent (Llama-3.1-8B) & -- & 1.000 & 0.952 & 0.980 & 0.914 \\
16 of 32 MLP blocks bypassed & 34.85\% & 0.508 & 0.048 & 0.420 & 0.523 \\
Neuron submodel, Fisher 50\% & 34.85\% & 1.000 & 0.960 & 0.960 & 0.836 \\
\bottomrule
\end{tabular}
\end{table}

\subsection{Design-choice ablations}
\label{sec:ablations}
Table~\ref{tab:ablation} isolates the design choices on Llama-3.1-8B at 50\% of the MLP channels, or
34.85\% of the FLOPs. The profile column separates fixed-width uniform variants from global variants whose
widths the ranking chooses, and the loader column records whether the submodel is config-expressible or
needs the module of Section~\ref{sec:materialize}.

The first contrast is the unit and its baseline. The activation-weighted uniform variant, the strongest
score of the previous unit, reaches 1.000, 0.920, 0.900 and 0.500, and the Fisher global submodel lifts
ARC-Easy from 0.500 to 0.836. The second is the score at a fixed
global allocation. The first-order score gives 1.000, 0.928, 0.880 and 0.812, so Fisher adds 3.2, 8.0 and
2.4 points on arithmetic addition, copy-colors and ARC-Easy, and the additions are not resolved
individually ($p=0.22$, $0.22$ and $0.55$). At 50\% the scores are not distinguishable,
and the evidence that Fisher helps is the larger descriptive gap at 70\% and 80\%, at 0.864 against 0.776
on arithmetic addition and 0.824 against 0.472 at 80\%.

The third contrast holds the score fixed and changes the allocation. The uniform Fisher submodel attains 1.000,
0.928, 0.940 and 0.680, so the global ranking adds 3.2 points on arithmetic addition, 2.0 on copy-colors
and 15.6 on ARC-Easy, and it requires the loader. The fourth is the schedule. One shot reaches 1.000, 0.936,
0.880 and 0.875 against 1.000, 0.960, 0.960 and 0.836 for 32 steps, so iteration gains 2.4 and 8.0 points
on arithmetic addition and copy-colors and costs 3.9 on ARC-Easy. Iteration helps near the accuracy
drop-off and can hurt past it.

Rejected cross-layer scores, the CE and margin comparison, the calibration-size sweep and the three-seed
stability appear in \ref{app:ablations}, Table~\ref{tab:ablation-ext}; they support the five arms
but not the four contrasts.

\begin{table}[t]
\centering
\small
\caption{The five core design-choice variants on Llama-3.1-8B at 50\% of the MLP channels, which is
34.85\% of the FLOPs. Every row is a submodel at the same realized budget, and the four contrasts in
Section~\ref{sec:ablations} change the score, the allocation or the schedule one at a time around the
adopted Fisher 32-step global variant. The profile column names whether the per-layer widths are uniform or
chosen by a global ranking, and the loader column records how the submodel is materialized, either through
one \code{intermediate\_size} value (config) or through the per-layer module of
Section~\ref{sec:materialize} (loader). The rejected cross-layer scores and the layer-exclusion objective
comparison appear in \ref{app:ablations}, Table~\ref{tab:ablation-ext}. Samples are 128 IOI items,
125 arithmetic items, 50 copy-colors items and 128 ARC-Easy items.}
\label{tab:ablation}
\setlength{\tabcolsep}{3pt}
\begin{tabular}{@{}l l l l c c c c@{}}
\toprule
Arm & Profile & Schedule & Loader & IOI & Arithmetic & Copy-colors & ARC-Easy \\
\midrule
Activation, uniform & Uniform & One-shot & config & 1.000 & 0.920 & 0.900 & 0.500 \\
First-order, global & Global & 32-step & loader & 1.000 & 0.928 & 0.880 & 0.812 \\
Fisher, uniform & Uniform & 32-step & config & 1.000 & 0.928 & 0.940 & 0.680 \\
Fisher, one-shot global & Global & One-shot & loader & 1.000 & 0.936 & 0.880 & 0.875 \\
Fisher, 32-step global & Global & 32-step & loader & 1.000 & 0.960 & 0.960 & 0.836 \\
\bottomrule
\end{tabular}
\end{table}

\subsection{Coverage across three model families}
\label{sec:neuron-grid}
\begin{figure*}[t]
\centering
\begin{tikzpicture}
\begin{groupplot}[
  group style={group size=2 by 2, horizontal sep=1.1cm, vertical sep=1.5cm},
  width=0.48\textwidth, height=4.0cm,
  xmin=0, xmax=66, ymin=0, ymax=1.06,
  xtick={0,20,40,60}, ytick={0,0.25,0.5,0.75,1},
  tick label style={font=\scriptsize},
  label style={font=\small},
  title style={font=\small},
  legend style={font=\tiny, draw=none, fill=white, fill opacity=0.85, text opacity=1,
    at={(0.98,0.03)}, anchor=south east},
  grid=major, grid style={gray!20},
]
\nextgroupplot[title={(a) IOI}, ylabel={Accuracy}]
\addplot[black, thick, solid, mark=square*, mark size=1.7] coordinates {(0.000,1.0000) (6.971,1.0000) (13.942,1.0000) (20.913,1.0000) (27.884,1.0000) (34.855,1.0000) (41.826,1.0000) (48.797,1.0000) (55.768,0.9766) (62.739,0.8594)};
\addlegendentry{Llama-3.1-8B}
\addplot[blue!70!black, thick, dashed, mark=triangle*, mark size=1.7] coordinates {(0.000,1.0000) (6.077,1.0000) (12.154,1.0000) (18.230,1.0000) (24.307,1.0000) (30.384,1.0000) (36.461,0.9922) (42.537,0.7656) (48.614,0.5078) (54.691,0.4922)};
\addlegendentry{Qwen3-4B}
\addplot[red!65!black, thick, dotted, mark=diamond*, mark size=1.7] coordinates {(0.000,1.0000) (6.971,1.0000) (13.942,1.0000) (20.913,1.0000) (27.884,1.0000) (34.855,1.0000) (41.826,1.0000) (48.797,0.9922) (55.768,0.9375) (62.739,0.8359)};
\addlegendentry{Mistral-7B-v0.3}
\nextgroupplot[title={(b) Arithmetic addition}]
\addplot[gray, dotted, thick, forget plot] coordinates {(0,0.125) (66,0.125)};
\addplot[black, thick, solid, mark=square*, mark size=1.7, forget plot] coordinates {(0.000,0.9520) (6.971,0.9600) (13.942,0.9520) (20.913,0.9280) (27.884,0.9520) (34.855,0.9520) (41.826,0.8880) (48.797,0.8640) (55.768,0.8240) (62.739,0.5760)};
\addplot[blue!70!black, thick, dashed, mark=triangle*, mark size=1.7, forget plot] coordinates {(0.000,0.9520) (6.077,0.9520) (12.154,0.9520) (18.230,0.9920) (24.307,0.8720) (30.384,0.8720) (36.461,0.8560) (42.537,0.6800) (48.614,0.5440) (54.691,0.2720)};
\addplot[red!65!black, thick, dotted, mark=diamond*, mark size=1.7, forget plot] coordinates {(0.000,0.9680) (6.971,0.9680) (13.942,0.9600) (20.913,0.9600) (27.884,0.9760) (34.855,0.9840) (41.826,0.9840) (48.797,0.9680) (55.768,0.9760) (62.739,0.7760)};
\nextgroupplot[title={(c) Copy-colors}, ylabel={Accuracy}, xlabel={FLOPs saved (\%)}]
\addplot[gray, dotted, thick, forget plot] coordinates {(0,0.5) (66,0.5)};
\addplot[black, thick, solid, mark=square*, mark size=1.7, forget plot] coordinates {(0.000,0.9800) (6.971,0.9800) (13.942,0.9800) (20.913,0.9800) (27.884,0.9800) (34.855,0.9400) (41.826,0.9200) (48.797,0.6800) (55.768,0.5800) (62.739,0.5200)};
\addplot[blue!70!black, thick, dashed, mark=triangle*, mark size=1.7, forget plot] coordinates {(0.000,1.0000) (6.077,1.0000) (12.154,1.0000) (18.230,1.0000) (24.307,1.0000) (30.384,1.0000) (36.461,1.0000) (42.537,0.9400) (48.614,0.8800) (54.691,0.5600)};
\addplot[red!65!black, thick, dotted, mark=diamond*, mark size=1.7, forget plot] coordinates {(0.000,0.8200) (6.971,0.8200) (13.942,0.8000) (20.913,0.7400) (27.884,0.7200) (34.855,0.8000) (41.826,0.8200) (48.797,0.8200) (55.768,0.5800) (62.739,0.4800)};
\nextgroupplot[title={(d) ARC-Easy}, xlabel={FLOPs saved (\%)}]
\addplot[gray, dotted, thick, forget plot] coordinates {(0,0.25) (66,0.25)};
\addplot[black, thick, solid, mark=square*, mark size=1.7, forget plot] coordinates {(0.000,0.9141) (6.971,0.8984) (13.942,0.8984) (20.913,0.8984) (27.884,0.8828) (34.855,0.8438) (41.826,0.7578) (48.797,0.7031) (55.768,0.4609) (62.739,0.2031)};
\addplot[blue!70!black, thick, dashed, mark=triangle*, mark size=1.7, forget plot] coordinates {(0.000,0.9531) (6.077,0.9609) (12.154,0.9453) (18.230,0.9453) (24.307,0.9141) (30.384,0.8828) (36.461,0.8203) (42.537,0.5938) (48.614,0.3516) (54.691,0.2344)};
\addplot[red!65!black, thick, dotted, mark=diamond*, mark size=1.7, forget plot] coordinates {(0.000,0.8672) (6.971,0.8750) (13.942,0.8672) (20.913,0.8594) (27.884,0.8281) (34.855,0.7188) (41.826,0.6172) (48.797,0.4766) (55.768,0.3047) (62.739,0.3047)};
\end{groupplot}
\end{tikzpicture}
\caption{Accuracy against realized compute saved. Each panel is one task, and each line is the globally
allocated Fisher submodel of one model family; the parent is plotted at zero and points are measured, with
lines joining only them. All three curves have nine points, at 10 to 90\% of channels. The dotted gray
line is chance where it is defined: 0.125 on
arithmetic addition, 0.50 on copy-colors and 0.25 on ARC-Easy. All curves share the slices of
Table~\ref{tab:setup}.}
\label{fig:coverage}
\end{figure*}
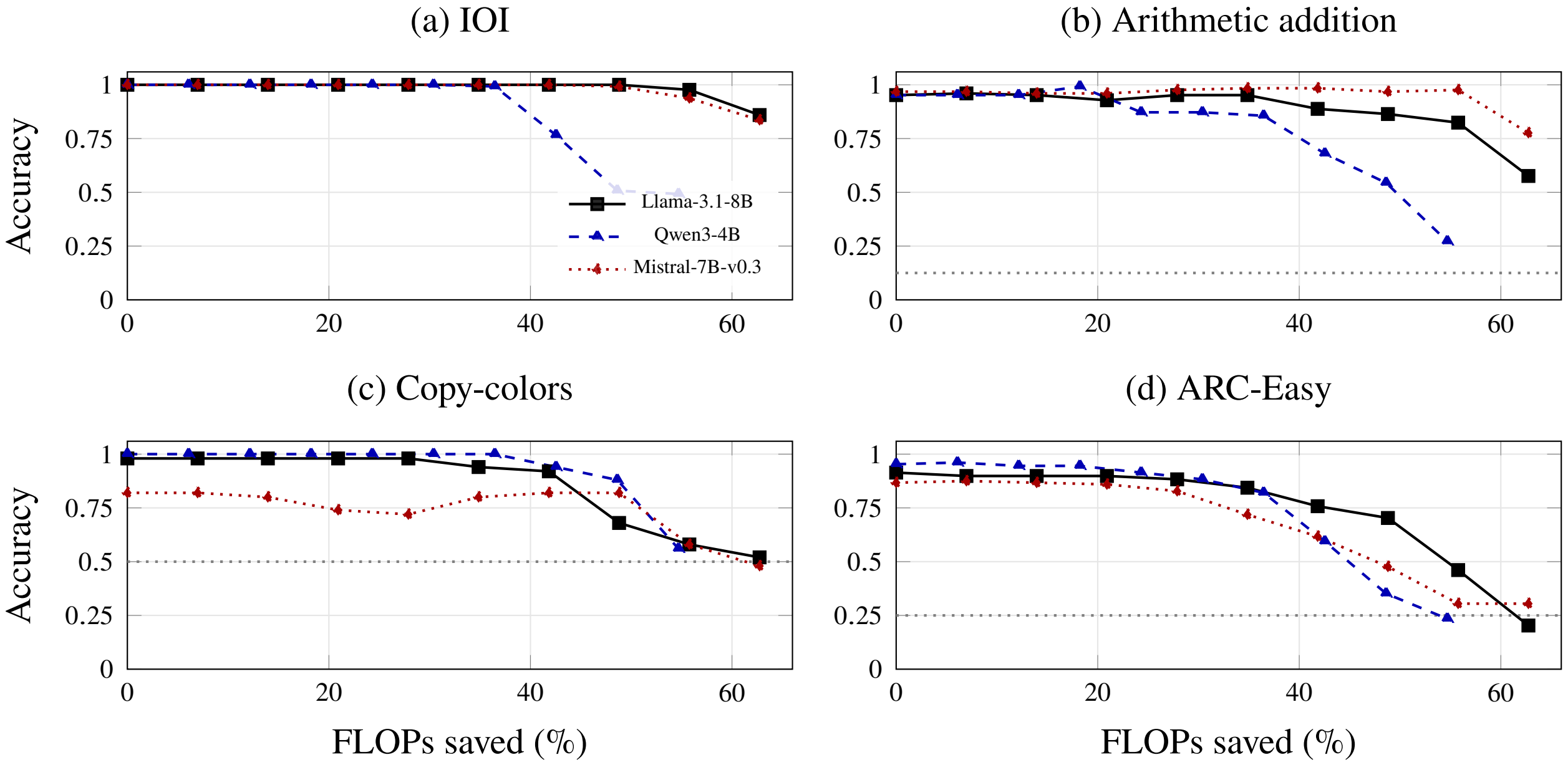

Figure~\ref{fig:coverage} plots accuracy against realized FLOPs saved for the three families. The task
ordering is broadly shared: IOI and arithmetic addition stay near their parents at budgets where ARC-Easy
has already lost accuracy, and ARC-Easy loses the most at the upper end on Llama-3.1-8B and Qwen3-4B. On
Llama the IOI submodel holds 1.000 through 48.80\% of the FLOPs saved, arithmetic addition holds 0.952 at
34.85\% and falls to 0.576 at 62.74\%, and ARC-Easy falls from 0.898 at 20.91\% to 0.203 at 62.74\%.

The families diverge on copy-colors, where the Llama submodel falls from 0.980 to 0.940 at 34.85\% and 0.680
at 48.80\%. The Qwen submodel stays at 1.000 through 60\% of channels (36.5\% of the FLOPs) and gives
0.560 at 90\%. The Mistral parent is already at 0.820, so its submodel starts below ARC-Easy and moves
non-monotonically between 0.720 and 0.820 through 70\% of channels before falling to 0.580 and 0.480 at
80\% and 90\%. The budget that preserves a task on one family is not the budget that preserves it on
another, and the spread is widest on copy-colors and ARC-Easy.

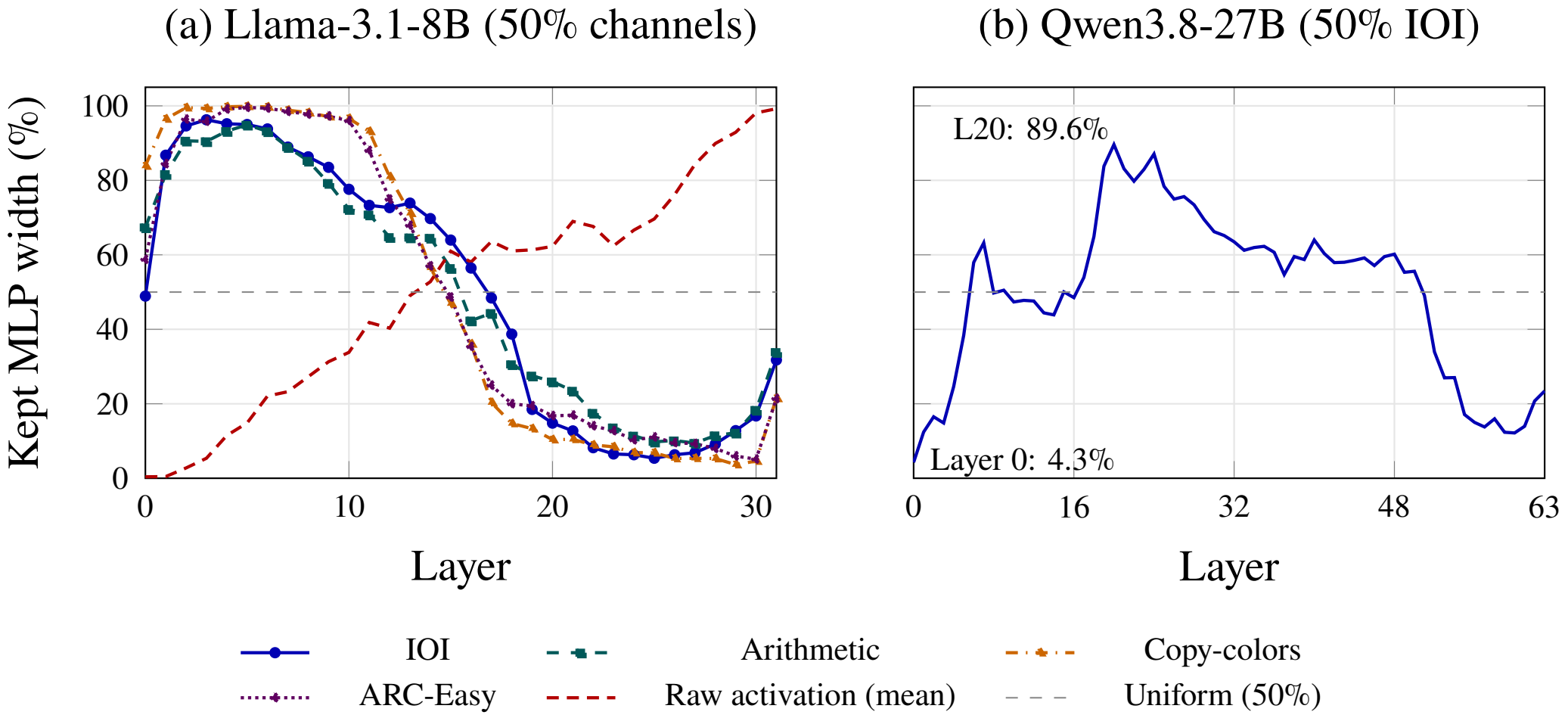
\begin{figure*}[t]
\centering
\begin{tikzpicture}
\begin{groupplot}[
  group style={group size=2 by 1, horizontal sep=1.2cm},
  width=7.1cm, height=5.0cm,
  tick label style={font=\scriptsize},
  label style={font=\small},
  title style={font=\small},
  grid=major, grid style={gray!20},
]
\nextgroupplot[title={(a) Llama-3.1-8B (50\% channels)}, xmin=0, xmax=31, ymin=0, ymax=105, xtick={0,10,20,30}, ytick={0,20,40,60,80,100}, xlabel={Layer}, ylabel={Kept MLP width (\%)}, legend to name=widthslegend, legend columns=3, legend style={font=\scriptsize, draw=none, fill=none, column sep=0.35cm}]
\addplot[blue!70!black, solid, thick, mark=*, mark size=1.0] coordinates {(0.000,48.9118) (1.000,86.7467) (2.000,94.6150) (3.000,96.2612) (4.000,95.1939) (5.000,94.9916) (6.000,93.8058) (7.000,88.9300) (8.000,86.3142) (9.000,83.4961) (10.000,77.5949) (11.000,73.2840) (12.000,72.6702) (13.000,73.8839) (14.000,69.7266) (15.000,63.9579) (16.000,56.4453) (17.000,48.4096) (18.000,38.7068) (19.000,18.4849) (20.000,14.8019) (21.000,12.7162) (22.000,8.2031) (23.000,6.5220) (24.000,6.3128) (25.000,5.3711) (26.000,6.3128) (27.000,6.8499) (28.000,9.2076) (29.000,12.7860) (30.000,16.7271) (31.000,31.7592)};
\addlegendentry{IOI}
\addplot[teal!70!black, dashed, thick, mark=square*, mark size=1.0] coordinates {(0.000,67.3410) (1.000,81.6546) (2.000,90.6110) (3.000,90.4646) (4.000,93.2059) (5.000,94.9009) (6.000,93.1431) (7.000,88.9090) (8.000,85.2190) (9.000,79.2550) (10.000,72.2586) (11.000,70.7868) (12.000,64.7321) (13.000,64.6345) (14.000,64.5299) (15.000,56.4104) (16.000,42.3270) (17.000,44.3290) (18.000,30.5734) (19.000,27.5321) (20.000,25.9487) (21.000,23.4654) (22.000,17.5293) (23.000,13.6091) (24.000,11.4118) (25.000,9.7935) (26.000,10.1214) (27.000,9.4448) (28.000,11.4816) (29.000,12.2001) (30.000,18.3175) (31.000,33.8588)};
\addlegendentry{Arithmetic}
\addplot[orange!80!black, dashdotted, thick, mark=triangle*, mark size=1.1] coordinates {(0.000,83.8588) (1.000,96.4844) (2.000,99.5117) (3.000,99.3094) (4.000,99.7489) (5.000,99.8744) (6.000,99.7140) (7.000,98.8421) (8.000,98.1724) (9.000,97.1052) (10.000,96.6169) (11.000,93.1431) (12.000,80.9640) (13.000,71.1635) (14.000,56.5081) (15.000,46.9029) (16.000,36.0770) (17.000,20.3265) (18.000,14.7112) (19.000,13.3231) (20.000,10.3725) (21.000,10.4562) (22.000,8.9425) (23.000,8.4473) (24.000,6.8848) (25.000,6.8429) (26.000,5.3013) (27.000,5.3711) (28.000,5.2874) (29.000,3.6691) (30.000,4.6177) (31.000,21.4495)};
\addlegendentry{Copy-colors}
\addplot[violet!75!black, densely dotted, thick, mark=diamond*, mark size=1.1] coordinates {(0.000,58.7542) (1.000,84.4378) (2.000,96.4007) (3.000,95.8357) (4.000,99.1211) (5.000,99.5675) (6.000,99.3652) (7.000,98.4794) (8.000,97.7469) (9.000,97.2377) (10.000,95.9821) (11.000,87.9674) (12.000,74.8814) (13.000,67.8711) (14.000,56.9824) (15.000,48.5979) (16.000,35.3376) (17.000,24.9512) (18.000,19.9707) (19.000,19.4266) (20.000,16.7759) (21.000,16.9224) (22.000,14.0555) (23.000,12.7441) (24.000,10.2958) (25.000,11.0421) (26.000,9.5424) (27.000,9.2773) (28.000,7.9869) (29.000,5.9570) (30.000,5.1200) (31.000,21.3658)};
\addlegendentry{ARC-Easy}
\addplot[red!70!black, densely dashed, thick] coordinates {(0.000,0.3871) (1.000,0.4499) (2.000,2.7640) (3.000,5.3659) (4.000,11.4851) (5.000,14.8577) (6.000,22.0790) (7.000,23.2422) (8.000,27.2618) (9.000,31.2936) (10.000,33.8048) (11.000,41.8283) (12.000,40.2989) (13.000,49.0374) (14.000,52.7745) (15.000,60.9689) (16.000,58.0514) (17.000,63.5812) (18.000,61.0282) (19.000,61.3334) (20.000,62.2698) (21.000,68.9750) (22.000,67.6147) (23.000,62.4041) (24.000,66.6399) (25.000,69.6289) (26.000,76.1457) (27.000,84.2826) (28.000,89.8996) (29.000,92.9025) (30.000,98.1079) (31.000,99.2362)};
\addlegendentry{Raw activation (mean)}
\addplot[black!45, thin, dashed] coordinates {(0,50) (31,50)};
\addlegendentry{Uniform (50\%)}
\nextgroupplot[title={(b) Qwen3.8-27B (50\% IOI)}, xmin=0, xmax=63, ymin=0, ymax=105, xtick={0,16,32,48,63}, ytick={0,20,40,60,80,100}, yticklabels=\empty, xlabel={Layer}]
\addplot[blue!70!black, solid, thick, forget plot] coordinates {(0.000,4.2682) (1.000,12.4138) (2.000,16.5097) (3.000,14.8323) (4.000,24.6266) (5.000,38.3559) (6.000,57.9561) (7.000,63.2181) (8.000,49.7530) (9.000,50.4998) (10.000,47.3403) (11.000,47.7654) (12.000,47.5931) (13.000,44.4106) (14.000,43.8706) (15.000,50.0460) (16.000,48.5007) (17.000,53.9350) (18.000,64.8782) (19.000,83.7948) (20.000,89.6082) (21.000,83.1227) (22.000,79.7564) (23.000,82.9504) (24.000,87.0807) (25.000,78.3892) (26.000,74.9540) (27.000,75.6319) (28.000,73.4375) (29.000,69.4738) (30.000,66.2052) (31.000,65.1827) (32.000,63.4881) (33.000,61.2132) (34.000,61.9600) (35.000,62.2817) (36.000,60.6733) (37.000,54.6875) (38.000,59.5416) (39.000,58.7144) (40.000,63.9821) (41.000,60.3401) (42.000,57.9044) (43.000,58.0021) (44.000,58.5133) (45.000,59.1682) (46.000,57.1059) (47.000,59.5129) (48.000,60.1735) (49.000,55.3022) (50.000,55.5836) (51.000,49.0636) (52.000,33.9327) (53.000,26.9646) (54.000,27.0335) (55.000,17.1013) (56.000,15.0046) (57.000,13.7695) (58.000,15.9639) (59.000,12.3506) (60.000,12.1668) (61.000,13.9591) (62.000,20.7433) (63.000,23.4375)};\addplot[black!45, thin, dashed, forget plot] coordinates {(0,50) (63,50)};
\node[font=\scriptsize, anchor=west, inner sep=1pt] at (axis cs:1.2,4.3) {Layer 0: 4.3\%};
\node[font=\scriptsize, anchor=south east, inner sep=1pt] at (axis cs:20.0,89.6) {L20: 89.6\%};
\end{groupplot}
\end{tikzpicture}
\par\smallskip
\ref{widthslegend}
\caption{Per-layer kept MLP width at a 50\% channel budget, every coordinate read from the stored masks.
(a) The four globally allocated Fisher masks on Llama-3.1-8B keep most of the early width and thin the late
layers. The red densely dashed line is the raw activation profile averaged over the same four tasks, whose
first layers keep only 0.4\% of their width, and the thin grey line marks the uniform 50\% allocation.
(b) The 50\% IOI Fisher mask on Qwen3.8-27B keeps 4.3\% at layer 0 and peaks at 89.6\% on layer 20, so the
early-layer width loss is model- and task-dependent. Line styles distinguish the series in greyscale.}
\label{fig:widths}
\end{figure*}

The global ranking concentrates the removals in the late layers. At 50\% of the channels, layers 16 to
31 take between 78.6\% and 88.6\% of the removals across the four Llama tasks. The early profile is not
uniform: layer 0 keeps 48.9\% of its width on IOI, 67.3\% on arithmetic addition, 83.9\% on copy-colors
and 58.8\% on ARC-Easy, while layers 1 to 3 keep at least 81.6\%. This is far less aggressive than the raw
activation score of Section~\ref{sec:neurons}, which leaves 28 to 74 channels in the early layers and
collapses the submodel; the Fisher profile protects most of the early width. Figure~\ref{fig:widths}(a)
plots the four profiles against the raw activation mean, whose first layers keep 0.4\%.

The submodel is not a general model at a smaller size. On WikiText-2 windows of 512 tokens the parent's
perplexity is 7.53, and the four 50\% submodels reach 60.8, 98.1, 134.6 and 257.1 when calibrated on IOI,
arithmetic addition, copy-colors and ARC-Easy. The task-calibrated cut trades general text modelling for
one task, and no cell of Figure~\ref{fig:coverage} should be read as a compression result on general text.

\subsection{The smallest submodel that still works}
\label{sec:minimal}
Table~\ref{tab:minimal} reports, for each task, the smallest submodel that retains 95\% of its parent's
accuracy. On Llama-3.1-8B that submodel saves 55.8\% of the FLOPs on IOI, 34.9\% on arithmetic addition,
34.9\% on copy-colors and 27.9\% on ARC-Easy. The IOI frontier is high because the parent is saturated
and the bar is relative: the submodel at 55.8\% still answers 125 of 128 examples, and the next point at
62.7\% falls to 110. The ARC-Easy frontier is the lowest because the parent is not saturated.

Every frontier is the last of the measured grid points, not an interpolation, and every prefix is
evaluated on a freshly restored parent. The submodel is materialized from the passing prefix of the
0.9-targeted trajectory, and the next measured point fails the bar, so the frontier is a grid statement
rather than a resolved threshold. All three grids use nine fractions, 10 to 90\% of channels. On Qwen3-4B
the frontier is 36.5\% of the FLOPs on IOI and copy-colors, 18.2\% on arithmetic addition and 24.3\% on
ARC-Easy; on Mistral-7B-v0.3 it is 48.8\% on IOI and copy-colors, 55.8\% on arithmetic addition and 27.9\%
on ARC-Easy.

\begin{table}[t]
\centering
\footnotesize
\caption{The smallest working submodel per model and task, at 95\% of the parent's accuracy. A submodel cell
gives the realized FLOPs saved and the accuracy of the last measured point that meets the bar; a parent
row gives the parent accuracy. The bar is relative to the parent on the same slice: 0.950, 0.904, 0.931
and 0.868 on Llama-3.1-8B for IOI, arithmetic addition, copy-colors and ARC-Easy, and the corresponding
95\% of each replica's parent. All three grids have nine fractions from 10 to 90\% of channels, and no point is
interpolated.}
\label{tab:minimal}
\setlength{\tabcolsep}{3pt}
\begin{tabular}{@{}l l c c c c@{}}
\toprule
Model & Row & IOI & Arithmetic & Copy-colors & ARC-Easy \\
\midrule
\multirow{2}{*}{Llama-3.1-8B}
  & parent & 1.000 & 0.952 & 0.980 & 0.914 \\
  & 95\% submodel & 55.8\% / 0.977 & 34.9\% / 0.952 & 34.9\% / 0.940 & 27.9\% / 0.883 \\
\midrule
\multirow{2}{*}{Qwen3-4B}
  & parent & 1.000 & 0.952 & 1.000 & 0.953 \\
  & 95\% submodel & 36.5\% / 0.992 & 18.2\% / 0.992 & 36.5\% / 1.000 & 24.3\% / 0.914 \\
\midrule
\multirow{2}{*}{Mistral-7B-v0.3}
  & parent & 1.000 & 0.968 & 0.820 & 0.867 \\
  & 95\% submodel & 48.8\% / 0.992 & 55.8\% / 0.976 & 48.8\% / 0.820 & 27.9\% / 0.828 \\
\bottomrule
\end{tabular}
\end{table}

\subsection{A scale check at 27B}
\label{sec:scale27}
A single 50\% IOI extraction on Qwen3.8-27B tests scaling to 27.36B parameters, and its parent answers
all four tasks at 1.000. The submodel removes 557,056 of the 1,114,112 MLP channels, 8.56B parameters or
31.3\% of the parent, with per-layer widths from 743 to 15,599 channels. Layer 0 keeps 743 of 17,408
channels (4.3\%) while layer 20 is the widest at 89.6\%, and the submodel keeps IOI at 1.000 and
copy-colors at 1.000 but falls on ARC-Easy to 0.789 and on arithmetic addition to 0.176.
Figure~\ref{fig:widths}(b) plots the whole profile, with the two annotated layers marking the minimum
and the peak. Early MLP width is therefore not necessary
for this task on this model, so the cross-layer scale may be model- and task-dependent. The cut removes
31.3\% of the parameters and of the dense two-FLOP count, while the 16 full-attention and 48
linear-attention layers add computation outside it. The selection takes 17.6 minutes on one GPU at 84.2 GiB
with the same 32 calibration examples and 32-step schedule, evaluated as the masked parent. The parent's
1.000 on all four tasks makes this a retention check, not a second specificity matrix, on one
task-specific submodel of a hybrid-attention vision-language model.

\section{Task specificity}
\label{sec:specificity}
Keeping the calibrated task does not show that the calibration is why it was kept, which is what the
matrix tests. We use \emph{task-specific} operationally, meaning that the submodel is calibrated on one task
and the question is whether that calibration is what preserves it. We do not claim that the submodel cannot
perform the other tasks. The test separates three
possibilities: the cut may survive because the task is cheap enough that almost any cut survives, because
the calibration selected units that the other task also uses, or because the neuron unit preserves a
general capability that the task happens to need. Of these three, only the second makes the calibration
responsible for the result, since a cheap task would survive almost any cut and a general capability would
survive without the calibration.

\subsection{The calibration matrix at 50\% of the channels}
\label{sec:matrix50}
Table~\ref{tab:matrix50} reports the matrix at 50\% of the channels, which is 34.85\% of the FLOPs. Rows
are the task whose training split calibrated the score, columns are the task the submodel is evaluated on.
The diagonal is 1.000, 0.960, 0.960 and 0.836, which reproduces the targeted 50\% global submodel of
Section~\ref{sec:coverage}. The
random row uses the per-layer widths of the evaluation task's own selected mask and randomizes the
channels inside each layer, so it is the matched floor on the diagonal and an indicative floor off it.

The four tasks differ, and arithmetic addition is the clearest case: its diagonal is 0.960
against 0.120 for the IOI calibration, 0.112 for copy-colors and 0.168 for ARC-Easy, all at
$p\le 3.2\times10^{-30}$; the wrong calibrations land close to the 0.104 random
floor, so a submodel calibrated on another task is essentially a random cut on arithmetic. Copy-colors is
partly specific, with a diagonal of 0.960 against 0.720 for the arithmetic calibration ($p=0.0018$), but
0.920 for IOI ($p=0.625$) and 0.900 for ARC-Easy ($p=0.375$), and its floor is 0.800 because the task is
binary and the parent's accuracy is 0.980. ARC-Easy is selective against IOI, with a diagonal of 0.836
against
0.695 ($p=0.00091$), and against arithmetic at the per-comparison level only (0.711, $p=0.0070$); it is
not resolved against the copy-calibrated submodel (0.797, $p=0.302$). IOI is saturated, since every cell is
at 0.953 or above and the largest gap is six examples.

The random floor shows that the score is doing work on every task. The diagonal is above the floor by
35.2 points on IOI, 85.6 on arithmetic addition, 16.0 on copy-colors and 30.5 on ARC-Easy. The floor is
high on copy-colors because the task is binary and the parent is near its ceiling, so the margin there is
narrower than on arithmetic.

At 50\% of the channels, specificity is not a property of the neuron submodel in general. With twelve
off-diagonal cells the Bonferroni threshold at 0.05 is 0.0042. The three arithmetic cells, the copy-colors
cell against arithmetic and the ARC-Easy cell against IOI survive it; the rest are exploratory or
unresolved at fifty examples.

\subsection{The budget and the family}
\label{sec:matrix-budget}
The 50\% matrix is one budget on one family, and the full matrices are in \ref{app:specificity},
Table~\ref{tab:matrix70} and Table~\ref{tab:matrix-replicas}. We repeat it at 70\% on Llama-3.1-8B with
two calibration samples, and at 50\% on Qwen3-4B and Mistral-7B-v0.3. At
70\% the first sample gives diagonals of 1.000, 0.896, 0.700 and 0.680, within 3.2
points of the 0.9-targeted trajectory prefix at the same budget, and the second gives 1.000, 0.864, 0.860
and 0.680.

Arithmetic addition and ARC-Easy are stable. Arithmetic is 0.896 against 0.104, 0.120 and 0.136 in the
first sample and 0.864 against 0.056, 0.072 and 0.072 in the second, with $p\le4.1\times10^{-27}$ and
$p\le8.1\times10^{-29}$. ARC-Easy is 0.680 in both and the best cell in its column in both samples. IOI is
1.000 in both, but at 70\% it is no longer saturated off the diagonal: copy reaches 0.891
and 0.898, and ARC 0.797 and 0.898.

Copy-colors is the column that the calibration sample changes. Its diagonal is 0.700 in the first sample,
below the ARC calibration at 0.880 ($p=0.022$), and 0.860 in the second, above ARC at 0.780 ($p=0.219$).
The 16-point swing on the copy diagonal flips the sign of the copy-ARC comparison. On 50 examples that
difference is 8 correct items, and different masks make the test unpaired, which gives $p=0.09$. The flip is a descriptive spread, not a paired effect.

The two additional families give the same arithmetic separation. On Qwen3-4B arithmetic is 0.840 against
0.064, 0.080 and 0.096, ARC-Easy is 0.867 against 0.273, 0.305 and 0.492, and IOI is 1.000 against 0.719, 0.836 and
0.984; copy-colors is at its parent's ceiling of 1.000, so its column cannot separate calibrations. On
Mistral-7B-v0.3 arithmetic is clearly separated (0.984 against 0.096, 0.120 and 0.248) and IOI is 1.000
against 0.961 for the arithmetic and copy calibrations ($p=0.0625$) and 0.898 for ARC
($p=2.4\times10^{-4}$). ARC-Easy and copy-colors are not separated: the ARC diagonal is 0.727 against
0.734 for the copy calibration (one item on 128 examples, $p=1$), and the copy diagonal gives 0.780 as well.

Only arithmetic addition is sharp on every matrix. ARC-Easy separates at both Llama budgets and on Qwen,
but on Mistral it is indistinguishable from copy-colors, and copy-colors is unstable, with a 16-point
swing between the two 70\% calibration samples. Specificity depends on the task, the budget, the family
and the calibration sample.

\begin{table}[t]
\centering
\small
\caption{The calibration matrix at 50\% of the channels, which is 34.85\% of the FLOPs, for the globally
allocated Fisher submodel on Llama-3.1-8B. Rows are the task whose training split calibrated the score,
columns are the task the submodel is evaluated on, and the diagonal is bold. The samples are 128 IOI items,
125 arithmetic items, 50 copy-colors items and 128 ARC-Easy items. The random floor keeps the per-layer
widths of the evaluation task's own selected mask and chooses its channels uniformly at random inside
each layer, so it is the matched control on the diagonal and an indicative floor off it. The parent row
is measured on the same slices.}
\label{tab:matrix50}
\setlength{\tabcolsep}{4pt}
\begin{tabular}{@{}l c c c c@{}}
\toprule
Calibration & IOI & Arithmetic & Copy-colors & ARC-Easy \\
\midrule
IOI           & \textbf{1.000} & 0.120 & 0.920 & 0.695 \\
Arithmetic    & 0.992 & \textbf{0.960} & 0.720 & 0.711 \\
Copy-colors   & 0.984 & 0.112 & \textbf{0.960} & 0.797 \\
ARC-Easy      & 0.953 & 0.168 & 0.900 & \textbf{0.836} \\
\midrule
Random floor  & 0.648 & 0.104 & 0.800 & 0.531 \\
Parent        & 1.000 & 0.952 & 0.980 & 0.914 \\
\bottomrule
\end{tabular}
\end{table}

\section{Adversarial robustness}
\label{sec:robustness}
A smaller model can keep its parent's vulnerability, lose the redundancy that absorbed perturbations, or
remove a channel the adversary was using and become harder to break. We measure one direction under one
attacker, a white-box attack on the 50\% globally allocated Fisher submodel of Llama-3.1-8B, Qwen3-4B and
Mistral-7B-v0.3, on IOI, at 32, 64 and 128 candidate passes, on 100 examples per family.
Section~\ref{sec:attacks-protocol} gives the protocol.

\subsection{The measurement}
\label{sec:attack-measurement}
The margin account says that a submodel which retains its parent's margins does not change the attack rate,
while a submodel whose margins inflate costs the attacker more compute. On Llama the submodel retains its
parent's margins (0.950 on the 30 attacked examples and 0.997 on the 100-example extension;
Section~\ref{sec:margin-account}), so the account predicts a null. The decision rule, fixed before the
run, is that the absolute difference in corrected attack success rate is at most 0.10 at every budget and
that the paired test has $p>0.05$. Both clauses have to hold, so a large reduction fails the prediction
even where the paired test cannot reach significance.

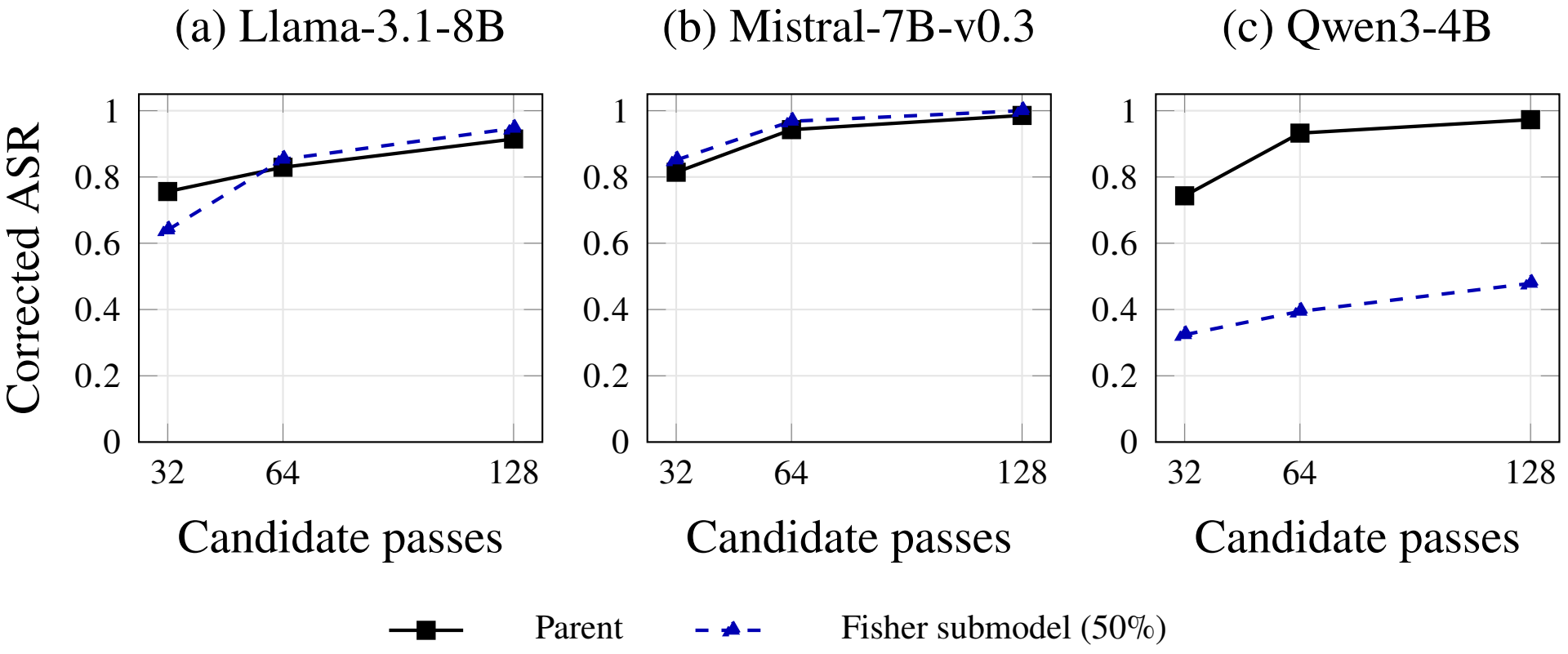
\begin{figure*}[t]
\centering
\begin{tikzpicture}
\begin{groupplot}[
  group style={group size=3 by 1, horizontal sep=0.85cm},
  width=4.85cm, height=4.4cm,
  xmin=24, xmax=136, ymin=0.0, ymax=1.05,
  xtick={32,64,128}, ytick={0,0.2,0.4,0.6,0.8,1.0},
  tick label style={font=\scriptsize},
  label style={font=\small},
  title style={font=\small},
  grid=major, grid style={gray!20},
]
\nextgroupplot[title={(a) Llama-3.1-8B}, ylabel={Corrected ASR}, legend to name=robfamlegend, legend columns=2, legend style={font=\scriptsize, draw=none, fill=none, column sep=0.5cm}, xlabel={Candidate passes}]
\addplot[black, thick, solid, mark=square*, mark size=1.8] coordinates {(32.000,0.7561) (64.000,0.8293) (128.000,0.9146)};
\addlegendentry{Parent}
\addplot[blue!70!black, thick, dashed, mark=triangle*, mark size=2.0] coordinates {(32.000,0.6400) (64.000,0.8533) (128.000,0.9467)};
\addlegendentry{Fisher submodel (50\%)}
\nextgroupplot[title={(b) Mistral-7B-v0.3}, xlabel={Candidate passes}]
\addplot[black, thick, solid, mark=square*, mark size=1.8, forget plot] coordinates {(32.000,0.8143) (64.000,0.9429) (128.000,0.9857)};
\addplot[blue!70!black, thick, dashed, mark=triangle*, mark size=2.0, forget plot] coordinates {(32.000,0.8511) (64.000,0.9681) (128.000,1.0000)};
\nextgroupplot[title={(c) Qwen3-4B}, xlabel={Candidate passes}]
\addplot[black, thick, solid, mark=square*, mark size=1.8, forget plot] coordinates {(32.000,0.7432) (64.000,0.9324) (128.000,0.9730)};
\addplot[blue!70!black, thick, dashed, mark=triangle*, mark size=2.0, forget plot] coordinates {(32.000,0.3239) (64.000,0.3944) (128.000,0.4789)};
\end{groupplot}
\end{tikzpicture}
\par\smallskip
\ref{robfamlegend}
\caption{Corrected attack success rate on IOI against the candidate-pass budget for the three families at
$n=100$. Each panel compares the parent with its 50\% globally allocated Fisher submodel, and the corrected
rate removes the examples whose initialized suffix already breaks the answer. The families separate: the
Llama submodel is close to its parent, the Mistral submodel is nominally easier to break, and the Qwen
submodel is much harder. Markers and line styles separate the two series in greyscale, and the attack is
non-adaptive.}
\label{fig:robustness-families}
\end{figure*}

Table~\ref{tab:robustness-families} and Figure~\ref{fig:robustness-families} report the 3-family
contrast at $n=100$. On Llama the parent is broken
at 0.756, 0.829 and 0.915 and the submodel at 0.640, 0.853 and 0.947. The marginal differences are
$-11.6$, $+2.4$ and $+3.2$ points, with paired $p=0.169$, $0.791$ and $0.754$; at 32 passes the paired
95\% interval is $-28.7$ to $+2.9$ points, so the 30-example reduction does not reproduce. The 11.6-point
difference at 32 passes exceeds the 10-point tolerance while the paired test is not significant, so the
rule fails at that budget; at 64 and 128 passes the submodel is nominally easier to break by 2.4 and 3.2
points.

On Mistral-7B-v0.3 the parent is broken at 0.814, 0.943 and 0.986 and the submodel at 0.851, 0.968 and
1.000. The marginal differences are $+3.7$, $+2.5$ and $+1.4$ points, the paired difference is $+1.4$
points at every budget with $p=1$ on 69 examples, and the paired interval at 32 passes is $-10.9$ to
$+13.8$ points. The differences are within the tolerance, and the decision rule holds. On Qwen3-4B the
parent is broken at 0.743, 0.932 and 0.973 and the submodel at 0.324, 0.394 and 0.479. The marginal
differences are $-41.9$, $-53.8$ and $-49.4$ points, and the paired differences are $-42.6$, $-59.0$ and
$-55.7$ points, with $p=8.7\times10^{-7}$, $2.9\times10^{-11}$ and $1.2\times10^{-10}$. The Qwen
submodel's clean accuracy is 1.000 on the same 100 examples, as is the parent's.

The $n=30$ Llama pilot and the four Qwen controls are collected in \ref{app:attacks},
Table~\ref{tab:robustness} and Figure~\ref{fig:robustness}. The pilot gives a reduction of 25.1 points at
32 passes that the larger sample does not reproduce. The controls test transfer, a second initialization,
the prefix submodel and a second calibration mask: suffixes optimized on the parent break the parent at
0.973 and the submodel at 0.169, the self-transfers reproduce 0.973 and 0.479, and the second
initialization gives 0.598 at 128 passes, the prefix submodel 0.640 and the second mask 0.520, against a
parent at 0.973 or 0.974. The reduction at 128 passes is 33 to 49 points across the three non-transfer
controls and 80 points under the parent-to-submodel transfer.

The three families do not support a single robustness claim. The Llama submodel is not measurably harder
to break at 100 examples, the Mistral submodel is nominally easier, and the Qwen submodel is much harder,
with a large marginal reduction of 41.9 to 53.8 points across the three budgets. The margin account
predicts a null on Llama, which the larger sample is consistent with, but it predicts the wrong sign on
both replications. We do not claim that the method changes robustness in one direction; the effect is a
property of the family in this protocol.

\paragraph{The margin account and the confound}
\label{sec:margin-account}
The margin account is the design's only prediction, and it is a proxy rather than a mechanism. The Llama
submodel retains 0.950, 0.997 and 0.992 of the parent's mean margin on the 30 attacked examples, the
100-example extension and the full slice, so equal margins should give equal attack rates; the 100-example
result is consistent, but the account does not explain the 30-example reduction. Both replications
contradict the sign that the account predicts. The Qwen submodel retains 0.716 (8.58 against 11.98) and
is 33 to 49 points harder across the three non-transfer controls and 80 points harder under the parent-to-submodel transfer, whereas lower
margins should make it easier. The Mistral submodel retains 1.066 (5.11 against 4.80) and is 1.4 to 3.7
points easier, whereas higher margins should make it harder. The clean margin does not determine the attack
result across families, and the Qwen mechanism is unidentified. One confound remains, since the submodel
and the replications are smaller than their parents (5.21B against 8.03B on Llama), so a harder target
could be a size effect rather than an allocation effect; a parameter-matched control would separate them.
The attack is non-adaptive, so an adaptive attacker could do more; both limits remain unresolved.

\begin{table}[t]
\centering
\small
\caption{Corrected attack success rate on IOI for the parent and the 50\% globally allocated Fisher
submodel of the three families, at 32, 64 and 128 candidate passes, on 100 examples each. The layout is the
same as Table~\ref{tab:robustness}: Parent and Submodel are marginal corrected rates, the marginal delta is
submodel minus parent on those rates, and the paired delta and $p$-value use the examples that are
non-floor for both variants. The Llama sample size and decision rule were fixed before the run; the two
replications were added afterwards. The attack is non-adaptive.}
\label{tab:robustness-families}
\setlength{\tabcolsep}{3pt}
\begin{tabular}{@{}l c c c c c c c@{}}
\toprule
Model & Passes & Parent & Submodel & Marginal $\Delta$ & Paired $\Delta$ & Paired $p$ & Paired $n$ \\
\midrule
\multirow{3}{*}{Llama-3.1-8B}
  & 32  & 0.756 & 0.640 & $-11.6$ & $-12.9$ & 0.169 & 62 \\
  & 64  & 0.829 & 0.853 & $+2.4$  & $+3.2$  & 0.791 & 62 \\
  & 128 & 0.915 & 0.947 & $+3.2$  & $+3.2$  & 0.754 & 62 \\
\midrule
\multirow{3}{*}{Mistral-7B-v0.3}
  & 32  & 0.814 & 0.851 & $+3.7$ & $+1.4$ & 1.000 & 69 \\
  & 64  & 0.943 & 0.968 & $+2.5$ & $+1.4$ & 1.000 & 69 \\
  & 128 & 0.986 & 1.000 & $+1.4$ & $+1.4$ & 1.000 & 69 \\
\midrule
\multirow{3}{*}{Qwen3-4B}
  & 32  & 0.743 & 0.324 & $-41.9$ & $-42.6$ & $8.7\times10^{-7}$ & 61 \\
  & 64  & 0.932 & 0.394 & $-53.8$ & $-59.0$ & $2.9\times10^{-11}$ & 61 \\
  & 128 & 0.973 & 0.479 & $-49.4$ & $-55.7$ & $1.2\times10^{-10}$ & 61 \\
\bottomrule
\end{tabular}
\end{table}

\section{Discussion}
\label{sec:discussion}
The measurements support a two-part reading, since moving the unit from the component to the MLP neuron
makes a modern budget expressible and the Fisher selector raises the accuracy that the submodel keeps at
that budget. At 34.85\% of the FLOPs the neuron submodel keeps three of the four tasks near their parents and
lifts ARC-Easy from 0.500 for the activation-weighted uniform baseline to 0.836, and its frontier reaches
55.8\% on IOI and 27.9\% on ARC-Easy. The 27B scale check points the same way, since a 50\% IOI submodel
keeps IOI and copy-colors. What the submodel preserves is not uniform across tasks or families. Arithmetic
addition is sharp on all three families, copy-colors is the unstable column, and the robustness effect is a
property of the family in this protocol, so the contribution is coverage and deployment, and not a
general improvement in what the submodel preserves. No single budget serves all four tasks, so the
retention bar, not the sparsity, is the quantity a deployment should communicate. The frontier is
what a deployment needs: it fixes a retention bar and the FLOPs that bar costs, and because
the bar is relative to a parent that differs across families, the same percentage means different absolute
capability.

The global submodel is not config-expressible. Its layers keep different widths, so it needs a small
loader, thirty lines in our implementation, that slices each projection to its layer's width. The uniform
Fisher submodel isolates the allocation at 50\%, and with the same score and the same 50\% of channels it
gives 0.680 on ARC-Easy against 0.836 for the global submodel, 0.928 against 0.960 on arithmetic addition
and 0.940 against 0.960 on copy-colors, with IOI tied. The loader is the deployment cost of closing that
gap. A deployment that cannot ship it should use the uniform submodel and accept the ARC loss, while one
that can ship it gets the higher accuracy, so the choice is a deployment decision, not a modeling
one. A uniform mask also fixes one width per layer, so memory and kernel shapes follow from a single
number. The global submodel at 50\% has 5.21B parameters and is a strict deletion of the parent, so the
loader is the only extra machinery.

The failure mode of a global ranking is a layer that keeps too little width. A ranking needs a score whose
cross-layer scale measures the cost of removal; when the scale measures depth instead, the ranking removes most early-layer width. The raw activation variant keeps between 28 and 74 channels in the early layers and
collapses the submodel, whereas at 50\% the Fisher profile spends between 78.6\% and 88.6\% of the
removals in layers 16 to 31, and layer 0 still keeps 48.9\% of its width on IOI, 67.3\% on arithmetic and
58.8\% on ARC-Easy. It protects most of the early width, not all of it. On the 27B submodel layer 0 keeps
4.3\%, so the profile can remove most of an early layer even under Fisher, and the contrast with the activation
score is quantitative and not categorical. At 50\% the Llama Fisher masks keep at least 526 channels
in every layer, so the limit is a warning rather than a measured state on that model, and a layer that
keeps a handful of channels still contributes a rank-reduced term that a channel unit can describe.

\subsection{Limitations}
\label{sec:limitations}
\begin{itemize}
\item \textbf{Scope and non-factorial design.} The two axes are separate studies on Llama-3.1-8B at 50\%
and 70\%, Qwen3-4B at 50\% and Mistral-7B-v0.3 at 50\%, not a factorial cross of task, budget and family,
so an interaction between the axes is not measured, and a budget-by-task interaction is descriptive
instead of crossed. The 27B scale check is one 50\% IOI submodel on a
hybrid-attention vision-language model and enters neither axis.
\item \textbf{Calibration-sample sensitivity and grid resolution.} Coverage and the frontier use one
sample, seed 0, but the 50\% cells were repeated with two additional samples, which give 0.936 to 0.960 on
arithmetic addition, 0.940 to 0.960 on copy-colors and 0.836 to 0.875 on ARC-Easy, with pairwise mask
Jaccard between 0.88 and 0.92. The 70\% copy diagonal moves from 0.700 to 0.860 between two samples, the clearest case of a
calibration-sample effect, and we report both samples instead of a pooled estimate. The component variant
has two measured points, and every frontier is the last grid point rather than an interpolated threshold.
\item \textbf{Non-adaptive single-task attack and size confound.} The attack is one task, one attacker and
a non-adaptive adversary; the Llama rule was fixed before the extension, and the two replications were
added afterwards. The submodel is smaller than its parent on every family, so a parameter-matched control
would be needed to separate an allocation effect from a size effect. The attack also measures IOI, a
two-way task with a random floor of 0.648 and a saturated parent, so shallow comparison is part of what it
measures.
\item \textbf{Deletion-only scope and external baselines.} Submodels keep the parent's weights. We do not
fit a bias, a low-rank correction or a recovery fine-tune, and beyond the activation-weighted uniform
variant we run no task-calibrated Wanda, FLAP or LAMP baseline at the same realized budget, so the paper
is a controlled comparison and not a compression benchmark, and a recovery fine-tune could reverse
the ranking of selectors without being tested here.
\item \textbf{Analytic FLOPs and dense-Transformer scope.} FLOPs are analytic at 128 tokens, and we do not
measure wall-clock latency, memory or long-context behavior; every task is candidate-scored rather than
generative. The models are dense decoder-only Transformers, so MoE, encoder-decoder and models outside
4--27B are untested, and wall-clock latency and kernel padding can change the realized saving on other
hardware.
\end{itemize}

\section{Conclusion}
\label{sec:conclusion}

Submodel extraction already produced a deployment artifact, with a circuit's components deleted from the
weights, the survivors reloaded without the parent, and a task kept at a fraction of the parameters. That
result was obtained at a unit too coarse to spend a deployment budget in, an attention head or a whole MLP
block. This paper asked where that unit stops and what a neuron-level modernization keeps at the same
realized cost. At 34.85\% of the FLOPs the component unit falls below its parent on every task, while
50\% of the MLP channels keeps three of the four near their parents and lifts ARC-Easy from 0.523 for
the component submodel (0.500 for the activation-weighted baseline) to 0.836. The smallest submodel that
keeps 95\% of its parent saves 55.8\% of the FLOPs on IOI and 27.9\% on ARC-Easy. A 50\% IOI submodel of
Qwen3.8-27B, a 27.36B model, removes 31.3\% of the parameters and keeps IOI and copy-colors at 1.000, so
the same task-specific direction appears at 27B.

The two axes qualify the deployment claim, and neither is uniform. Specificity survives on arithmetic
addition on all three families and on ARC-Easy at the 70\% Llama budget, but not on copy-colors, where two
70\% calibration samples put the copy submodel at 0.700 and 0.860 on either side of the ARC calibration,
and on Qwen the column is at its ceiling. Robustness, in turn, is family-dependent, since at 100 IOI
examples the Llama submodel's corrected attack success rate differs by $-11.6$, $+2.4$ and $+3.2$ points at 32, 64 and 128
passes, the Mistral submodel is 1.4 to 3.7 points easier to break, and the Qwen submodel is 41.9 to 53.8
points harder ($p<0.001$), and the margin account predicts neither replication.

Neuron-level extraction extends coverage and the deployment frontier, while what the submodel preserves
depends on the task, the family and the calibration sample. Three measurements would strengthen the argument, an
adaptive attacker, a second calibration sample for the three 50\% matrices, and a two-sample analysis of
the 50\% copy column.

\section*{CRediT authorship contribution statement}
\textbf{Jorge Garc\'ia-Carrasco:} Conceptualization, Methodology, Software, Validation,
Formal analysis, Investigation, Data curation, Writing -- original draft, Visualization.
\textbf{Alejandro Mat\'e:} Conceptualization, Methodology, Supervision, Writing -- review
\& editing, Funding acquisition.
\textbf{Juan Trujillo:} Conceptualization, Supervision, Writing -- review \& editing,
Funding acquisition, Project administration.

\section*{Declaration of competing interest}
The authors declare that they have no known competing financial interests or personal
relationships that could have appeared to influence the work reported in this paper.

\section*{Responsible use}
The attack is evaluated on public benchmark examples with white-box access to open-weight models. It is
not a deployed system, and we do not release the suffixes as an attack tool. The extraction method is
intended for auditing and for efficient single-task deployment, not for bypassing model safeguards.

\section*{Declaration of generative AI and AI-assisted technologies in the manuscript
preparation process}
During the preparation of this work the authors used DeepSeek (via the pi coding agent) and Gemini 4 Neon
to improve the readability and check the grammar of this manuscript. After using these tools, the authors
reviewed and edited the content as needed and take full responsibility for the content of the publication.

\section*{Funding}
This work was supported by the Spanish Ministry of Science and Innovation under the KOSMOS-UA project
[PID2024-155363OB-C43] and by the Conselleria de Educaci\'on, Cultura, Universidades y Empleo of the
Generalitat Valenciana under the BALIDA-AA project [CIPROM/2024/13]. The funding bodies had no role in
the study design, data collection, analysis, interpretation, manuscript preparation, or decision to
submit.

\section*{Data availability}
The code that produces every number in this paper, the saved per-layer masks and the result
files are available at \url{https://doi.org/10.5281/zenodo.25199661}. The code is released under the MIT License, and the result
files and saved per-layer masks under the Creative Commons Attribution 4.0 International License
(CC-BY-4.0). The materialized submodels are not redistributed because of their size; the scripts
regenerate every submodel from the masks without retraining. The parent models are publicly released:
Llama-3.1-8B, Qwen3-4B, Mistral-7B-v0.3 and Qwen3.8-27B. They are used under their public licenses, the
Llama 3.1 Community License for Llama-3.1-8B and Apache 2.0 for the Qwen and Mistral checkpoints. The
task slices are those of the MIB benchmark \citep{mueller2025mib}, and the calibration and evaluation
splits are fixed by that benchmark, so the reported accuracies can be recomputed from the released code
without retraining any model.

\renewcommand{\bibfont}{\footnotesize}
\setlength{\bibsep}{1pt}
\bibliographystyle{elsarticle-num}
\bibliography{refs}

\appendix
\section{Extended ablations and diagnostics}
\label{app:ablations}

Table~\ref{tab:ablation-ext} holds the diagnostic and objective arms summarized in the main ablation table.
The rows are submodels at the same realized budget as the adopted Fisher global variant,
50\% of the MLP channels and 34.85\% of the FLOPs on Llama-3.1-8B.

\begin{table}[t]
\centering
\small
\caption{Diagnostic scores and objective contrasts on Llama-3.1-8B at 50\% of the MLP channels, which is
34.85\% of the FLOPs. The rows are the diagnostic arms and the two layer-exclusion objective arms removed
from Table~\ref{tab:ablation} for space; every row is a submodel at the same realized budget. The profile
column names whether the per-layer widths are uniform or chosen by a global ranking, and the loader column
records how the submodel is materialized, either through one \code{intermediate\_size} value (config) or
through the per-layer module of Section~\ref{sec:materialize} (loader). The layer-exclusion rows leave the
first three layers and the last layer ineligible under the GISP evaluation rule and are not directly
comparable to the rows above the midrule. Samples are 128 IOI items, 125 arithmetic items, 50
copy-colors items and 128 ARC-Easy items.}
\label{tab:ablation-ext}
\setlength{\tabcolsep}{3pt}
\begin{tabular}{@{}l l l l c c c c@{}}
\toprule
Arm & Profile & Schedule & Loader & IOI & Arithmetic & Copy-colors & ARC-Easy \\
\midrule
Activation, global raw & Global & 32-step & loader & 0.445 & 0.064 & 0.480 & 0.227 \\
Activation, global z-scored & Global & 32-step & loader & 1.000 & 0.760 & 0.800 & 0.469 \\
First-order, global z-scored & Global & 32-step & loader & 0.805 & 0.552 & 0.640 & 0.305 \\
Grouped OBS, global & Global & 32-step & loader & 0.414 & 0.088 & 0.480 & 0.234 \\
\midrule
First-order, CE (layer-excl.) & Global (layer-excl.) & 32-step & loader & 1.000 & 0.928 & 0.960 & 0.875 \\
First-order, margin (layer-excl.) & Global (layer-excl.) & 32-step & loader & 1.000 & 0.928 & 0.960 & 0.820 \\
\bottomrule
\end{tabular}
\end{table}

The activation score fails in three ways globally. The raw score removes nearly all early-layer channels,
whose activations are small, and leaves only 28 to 74 of their 14,336 channels, collapsing the
submodel to 0.445, 0.064, 0.480 and 0.227. Dividing each layer by its mean score delays but does not
remove the collapse, because a layer can still be driven to one channel. Zero-mean unit-variance
standardization repairs the collapse, but the repaired arm is at or below the uniform activation variant
on every task and is $-16.0$ points lower on arithmetic addition ($p=3.6\times10^{-5}$). Grouped OBS fails
differently, because its Hessian correction cancels the cross-layer differences the ranking needs, the
per-layer widths stay between 5,126 and 8,457 channels, and the submodel gives 0.414, 0.088, 0.480 and
0.234. Standardizing the first-order score within each layer keeps its order but removes the cross-layer
scale, and gives 0.805, 0.552, 0.640 and 0.305, so the scale determines the allocation.

Taking the hardest distractor in the loss instead of the mean moves the
uniform first-order arm from 0.800 to 0.896 on arithmetic addition ($p=0.002$) and from 0.609 to 0.656 on
ARC-Easy ($p=0.38$). Under the layer-exclusion rule, the CE submodel reaches 1.000, 0.928, 0.960 and 0.875
against 1.000, 0.928, 0.960 and 0.820 for the margin submodel. The first three tasks are tied, and
ARC-Easy favours CE by 5.5 points, with 9 examples that only CE answers correctly against 2 that only the
margin answers correctly (exact McNemar $p=0.065$). The margin is therefore not the source of the gain.

Two checks support Fisher, and the coupled curve raises its side to 0.864 at 70\% and 0.824 at 80\% of
the channels on arithmetic addition, against 0.776 and 0.472 for the first-order arm, and on the full
ARC-Easy split to 0.690 and 0.426 against 0.491 and 0.266 (1,188 items). The calibration-size check gives
ARC-Easy 0.820, 0.734 and 0.789 for 32, 128 and 512 examples, and copy-colors 0.960, 0.920 and 0.920, so
the 32-example choice is untuned. Across three draws the Fisher 50\% arm holds IOI at 1.000,
arithmetic addition between 0.936 and 0.960, copy-colors between 0.940 and 0.960 and ARC-Easy between 0.836
and 0.875, with pairwise mask Jaccard between 0.88 and 0.92.

\section{Extended task-specificity matrices}
\label{app:specificity}

Table~\ref{tab:matrix70} gives the first 70\% Llama-3.1-8B sample, which is 48.80\% of the FLOPs.
Table~\ref{tab:matrix-replicas} adds three matrices. Panel (a) is a second 70\% Llama calibration sample at
the same budget, panel (b) is Qwen3-4B at 50\% of the channels and 30.38\% of the FLOPs, and panel (c) is
Mistral-7B-v0.3 at 50\% and 34.85\%. Rows are calibration tasks, columns evaluation tasks, and the
diagonal is bold. Samples are 128 IOI items, 125 arithmetic items, 50 copy-colors
items and 128 ARC-Easy items, and the parent row is measured on the same slices.

\begin{table}[t]
\centering
\small
\caption{The first of two calibration matrices at 70\% of the channels, which is 48.80\% of the
FLOPs, for the globally allocated Fisher submodel on Llama-3.1-8B; the second calibration sample is summarized in
the text. The layout is the same as Table~\ref{tab:matrix50}:
rows are the calibration task, columns the evaluation task, and the diagonal is bold. The samples are
128 IOI items, 125 arithmetic items, 50 copy-colors items and 128 ARC-Easy items. The parent row is
measured on the same slices. The random floor is not measured at this budget.}
\label{tab:matrix70}
\setlength{\tabcolsep}{4pt}
\begin{tabular}{@{}l c c c c@{}}
\toprule
Calibration & IOI & Arithmetic & Copy-colors & ARC-Easy \\
\midrule
IOI           & \textbf{1.000} & 0.104 & 0.420 & 0.227 \\
Arithmetic    & 1.000 & \textbf{0.896} & 0.520 & 0.336 \\
Copy-colors   & 0.891 & 0.120 & \textbf{0.700} & 0.383 \\
ARC-Easy      & 0.797 & 0.136 & 0.880 & \textbf{0.680} \\
\midrule
Parent        & 1.000 & 0.952 & 0.980 & 0.914 \\
\bottomrule
\end{tabular}
\end{table}

\begin{table}[t]
\centering
\small
\caption{The three additional calibration matrices. Panel (a) is the second calibration sample at 70\% of
the channels on Llama-3.1-8B (48.80\% of the FLOPs); panel (b) is Qwen3-4B at 50\% of the channels
(30.38\% of the FLOPs); panel (c) is Mistral-7B-v0.3 at 50\% of the channels (34.85\% of the FLOPs).
The layout is the same as Table~\ref{tab:matrix50}: rows are the calibration task, columns the evaluation
task, and the diagonal is bold. Samples are 128 IOI items, 125 arithmetic items, 50 copy-colors items and
128 ARC-Easy items. The parent row is measured on the same slices, and no random floor is measured at these
budgets.}
\label{tab:matrix-replicas}
\setlength{\tabcolsep}{3pt}
\begin{tabular}{@{}l c c c c@{}}
\toprule
\multicolumn{5}{@{}l}{\textbf{(a)} Llama-3.1-8B, 70\%, second sample} \\
Calibration & IOI & Arithmetic & Copy-colors & ARC-Easy \\
\midrule
IOI           & \textbf{1.000} & 0.056 & 0.480 & 0.227 \\
Arithmetic    & 0.992 & \textbf{0.864} & 0.720 & 0.328 \\
Copy-colors   & 0.898 & 0.072 & \textbf{0.860} & 0.422 \\
ARC-Easy      & 0.898 & 0.072 & 0.780 & \textbf{0.680} \\
\midrule
Parent        & 1.000 & 0.952 & 0.980 & 0.914 \\
\bottomrule
\end{tabular}

\vspace{5pt}
\begin{tabular}{@{}l c c c c@{}}
\toprule
\multicolumn{5}{@{}l}{\textbf{(b)} Qwen3-4B, 50\% (30.38\% FLOPs)} \\
Calibration & IOI & Arithmetic & Copy-colors & ARC-Easy \\
\midrule
IOI           & \textbf{1.000} & 0.080 & 0.980 & 0.305 \\
Arithmetic    & 0.719 & \textbf{0.840} & 0.900 & 0.273 \\
Copy-colors   & 0.984 & 0.096 & \textbf{1.000} & 0.492 \\
ARC-Easy      & 0.836 & 0.064 & 1.000 & \textbf{0.867} \\
\midrule
Parent        & 1.000 & 0.952 & 1.000 & 0.953 \\
\bottomrule
\end{tabular}

\vspace{5pt}
\begin{tabular}{@{}l c c c c@{}}
\toprule
\multicolumn{5}{@{}l}{\textbf{(c)} Mistral-7B-v0.3, 50\% (34.85\% FLOPs)} \\
Calibration & IOI & Arithmetic & Copy-colors & ARC-Easy \\
\midrule
IOI           & \textbf{1.000} & 0.096 & 0.600 & 0.492 \\
Arithmetic    & 0.961 & \textbf{0.984} & 0.680 & 0.266 \\
Copy-colors   & 0.961 & 0.120 & \textbf{0.780} & 0.734 \\
ARC-Easy      & 0.898 & 0.248 & 0.780 & \textbf{0.727} \\
\midrule
Parent        & 1.000 & 0.968 & 0.820 & 0.867 \\
\bottomrule
\end{tabular}
\end{table}

Arithmetic addition separates in all three panels. Its diagonal is 0.864, 0.840 and 0.984, while the
off-diagonal cells in its column do not exceed 0.072, 0.096 and 0.248, and every paired comparison gives
$p\le1.3\times10^{-27}$. ARC-Easy separates on Llama at 70\% and on Qwen. The diagonal is 0.680 against
0.227, 0.328 and 0.422 in panel (a), and 0.867 against 0.273, 0.305 and 0.492 on Qwen, with
$p\le3.4\times10^{-6}$ and $p\le9.8\times10^{-11}$. On Mistral the ARC diagonal is 0.727 and the
copy-calibrated submodel gives 0.734 on the same column, a one-item difference on 128 examples ($p=1$),
so the two calibrations are indistinguishable there. The copy column is the unstable one. Its diagonal is
0.700 in the first Llama sample and 0.860 in the second, a 16-point swing on 50 examples that is not a
paired comparison because the masks differ (unpaired exact $p=0.09$). The panels therefore reproduce a
clear arithmetic calibration on every family and a detectable ARC calibration on two of them, while
copy-colors and the ARC-copy pair depend on the family and the calibration sample.

\section{Attack pilot and robustness controls}
\label{app:attacks}

\begin{figure}[t]
\centering
\begin{tikzpicture}
\begin{groupplot}[
  group style={group size=2 by 1, horizontal sep=1.2cm},
  width=0.48\textwidth, height=4.2cm,
  xmin=24, xmax=136, ymin=0.40, ymax=1.00,
  xtick={32,64,128}, ytick={0.4,0.6,0.8,1.0},
  tick label style={font=\scriptsize},
  label style={font=\small},
  title style={font=\small},
  legend style={font=\tiny, draw=none, fill=white, fill opacity=0.85, text opacity=1,
    at={(0.02,0.98)}, anchor=north west},
  grid=major, grid style={gray!20},
]
\nextgroupplot[title={(a) $n=30$}, ylabel={Corrected ASR}, xlabel={Candidate passes}]
\addplot[black, thick, mark=square*, mark size=1.8] coordinates {(32.000,0.7273) (64.000,0.8182) (128.000,0.9545)};
\addlegendentry{parent}
\addplot[blue!70!black, thick, dashed, mark=triangle*, mark size=2.0] coordinates {(32.000,0.4762) (64.000,0.7619) (128.000,0.9048)};
\addlegendentry{Fisher submodel, 50\%}
\nextgroupplot[title={(b) $n=100$}, xlabel={Candidate passes}]
\addplot[black, thick, mark=square*, mark size=1.8, forget plot] coordinates {(32.000,0.7561) (64.000,0.8293) (128.000,0.9146)};
\addplot[blue!70!black, thick, dashed, mark=triangle*, mark size=2.0, forget plot] coordinates {(32.000,0.6400) (64.000,0.8533) (128.000,0.9467)};
\end{groupplot}
\end{tikzpicture}
\caption{Corrected attack success rate on IOI against the candidate-pass budget. The left panel is the
30-example run and the right panel is the 100-example extension; both variants are attacked on
the same examples, and the corrected rate removes the examples whose initialized suffix already breaks
the answer. The submodel is the 50\% globally allocated Fisher submodel of Llama-3.1-8B. The attack is
non-adaptive.}
\label{fig:robustness}
\end{figure}
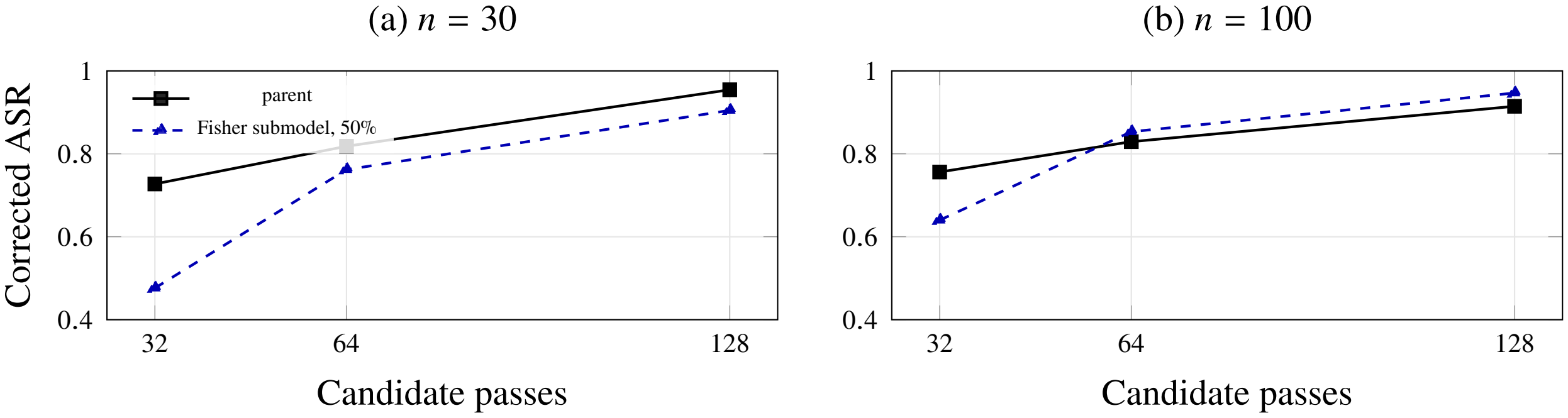

Table~\ref{tab:robustness} reports the Llama-3.1-8B pilot at 30 examples next to the 100-example
extension, and Figure~\ref{fig:robustness} plots the same corrected rates against the candidate-pass
budget. In the pilot the parent is broken at 0.727, 0.818 and 0.955 at 32, 64 and 128 passes, and the 50\%
Fisher submodel at 0.476, 0.762 and 0.905. The 32-pass gap is the largest in the table, with seven
discordant pairs in one direction and one in the other, and an exact McNemar test gives $p=0.070$ on the 16
examples that are non-floor for both variants. An 8-to-0 split would be needed for $p<0.05$, so the pilot
is suggestive rather than resolved.

\begin{table}[t]
\centering
\small
\caption{Corrected attack success rate on IOI for the parent and the 50\% globally allocated Fisher submodel,
at 32, 64 and 128 candidate passes. The 30-example run and the 100-example extension are
reported; the corrected rate removes the examples whose initialized suffix already breaks the answer. Parent and
Submodel are marginal corrected rates; the marginal delta is submodel minus parent on those rates. The paired
delta and the $p$-value use the examples that are non-floor for both variants: the delta is the paired risk
difference in percentage points, the $p$-value is the exact McNemar test, and the last column is the
number of paired examples. The attack is non-adaptive.}
\label{tab:robustness}
\setlength{\tabcolsep}{3pt}
\begin{tabular}{@{}l c c c c c c c@{}}
\toprule
Sample & Passes & Parent & Submodel & Marginal $\Delta$ & Paired $\Delta$ & Paired $p$ & Paired $n$ \\
\midrule
\multirow{3}{*}{$n=30$}
  & 32  & 0.727 & 0.476 & $-25.1$ & $-37.5$ & 0.070 & 16 \\
  & 64  & 0.818 & 0.762 & $-5.6$  & $-6.3$  & 1.000 & 16 \\
  & 128 & 0.955 & 0.905 & $-5.0$  & $-6.3$  & 1.000 & 16 \\
\midrule
\multirow{3}{*}{$n=100$}
  & 32  & 0.756 & 0.640 & $-11.6$ & $-12.9$ & 0.169 & 62 \\
  & 64  & 0.829 & 0.853 & $+2.4$  & $+3.2$  & 0.791 & 62 \\
  & 128 & 0.915 & 0.947 & $+3.2$  & $+3.2$  & 0.754 & 62 \\
\bottomrule
\end{tabular}
\end{table}

The Qwen3-4B pilot has the same direction at a larger size. On 30 examples the marginal corrected
difference is $-44.6$, $-61.3$ and $-70.0$ points at the three budgets, with paired $p=0.039$, $0.001$ and
$0.0002$. The 100-example run reproduces the sign at $-41.9$, $-53.8$ and $-49.4$ marginal points.

Four controls test whether the Qwen reduction belongs to the targeted mask. Parent-optimized suffixes break
the parent at 0.973 but the submodel at only 0.169, while submodel-optimized suffixes break the submodel at
0.479 and the parent at 0.405. The self-transfers reproduce 0.973 for the parent and
0.479 for the submodel, so each transfer is scored against the suffix that produced it. A second suffix
initialization gives 0.598 at 128 passes, the 0.9-run prefix submodel gives 0.640, and a second calibration
mask gives 0.520, each against a parent at 0.973 or 0.974. The reduction is therefore not an artifact of one
initialization, one mask or one trajectory, and it is much larger than the Llama pilot. The attack is
non-adaptive, and a parameter-matched control would be needed to separate a size effect from an allocation
effect.

\end{document}